\documentclass[10pt,letterpaper]{article}
\usepackage{arxiv_style}
\usepackage[dvipsnames]{xcolor}
\usepackage{graphicx}
\usepackage{amsmath,amssymb}
\usepackage{xspace}
\usepackage[format=plain,labelformat=simple,labelsep=period,font=small]{caption}
\usepackage[font=footnotesize,skip=3pt,subrefformat=parens]{subcaption}
\usepackage[shortlabels,inline]{enumitem}

\usepackage{algorithm}
\usepackage{algpseudocode}
\usepackage{booktabs}
\newtheorem{theorem}{Theorem}

\definecolor{linkblue}{rgb}{0.21,0.49,0.74}
\usepackage[pagebackref,breaklinks,colorlinks,allcolors=linkblue]{hyperref}
\usepackage[capitalize]{cleveref}
\hypersetup{
    pdftitle={Hands-on Policy Distillation for Diffusion},
    pdfauthor={}
}

\newcommand{\thetitle}{Hands-on Policy Distillation for Diffusion}
\title{\thetitle}

\author{
  {\name
  \begin{tabular}{@{}llll@{}}
      Kuanning Wang\textsuperscript{1,2} &
      Tianyi Xu\textsuperscript{1,*} &
      Chuyu Shen\textsuperscript{1,*} &
      Shengqian Li\textsuperscript{1} \\[0.3em]
      Yanwei Fu\textsuperscript{2} &
      Qi Dong\textsuperscript{1} &
      Xu Cai\textsuperscript{1,\ensuremath{\dagger}} &
    \end{tabular}
  }\\[0.4em]
  {\small\normalfont
    \textsuperscript{1}ByteDance\qquad
    \textsuperscript{2}Fudan University
  }\\[0.3em]
  {\small\normalfont
    \textsuperscript{*}Equal contribution\qquad
    \textsuperscript{\ensuremath{\dagger}}Project lead \& corresponding author
  }
}

\begin{document}
\maketitle
\begin{abstract}
We study cross-space long-trajectory distillation, a setting that has received limited research attention despite its substantial potential to advance diffusion models across both pretraining and post-training. In this setting, diffusion students inherit generative skills from pretrained teachers while preserving their original sampling schedules.
Nonetheless, backpropagating supervision from generated samples through long denoising trajectories remains challenging, as increasing computation alone does not ensure steady convergence, a limitation also well known in Reinforcement Learning (RL) when optimizing rewards on final outputs.
We present Hands-on Policy Distillation (HOPD), which achieves stable learning even with a small backward budget by matching distributions in teacher space. At its core is Additive Jump Backpropagation (AJB), a novel method that approximates trajectory outputs with bounded error using sparsely selected rollout steps and propagates supervision through independent local gradients. Moreover, AJB extends to and improves conventional step distillation and RL.
Experiments demonstrate effective knowledge transfer even between vastly different models, e.g., from 22B LTX-2.5 to a 1.3B Wan2.1 student. Notably, incorporating HOPD during pretraining boosts the GenEval score to 66.55\% in just 9 additional GPU-hours, while standard pretraining from the same checkpoint hovers around 37.73\% despite about ten times as much compute.
Our project page is available at \href{https://sressers.github.io/HOPD}{\texttt{HOPD}}.
\end{abstract}

\section{Introduction}
\label{sec:introduction}

Pretrained diffusion models offer a valuable yet underutilized source of generative knowledge for improving other models.
We seek to harness this knowledge to accelerate pretraining and improve post-training while preserving the original student architecture and sampling schedule, so that teacher supervision strengthens the native denoising process rather than compressing it into fewer steps. This leads to \emph{cross-space long-trajectory distillation}, a setting that has received limited research attention despite its potential to enhance diffusion models at every stage of training.

\begin{figure*}[t]
    \centering
    \captionsetup{type=figure}
    \includegraphics[width=\linewidth]{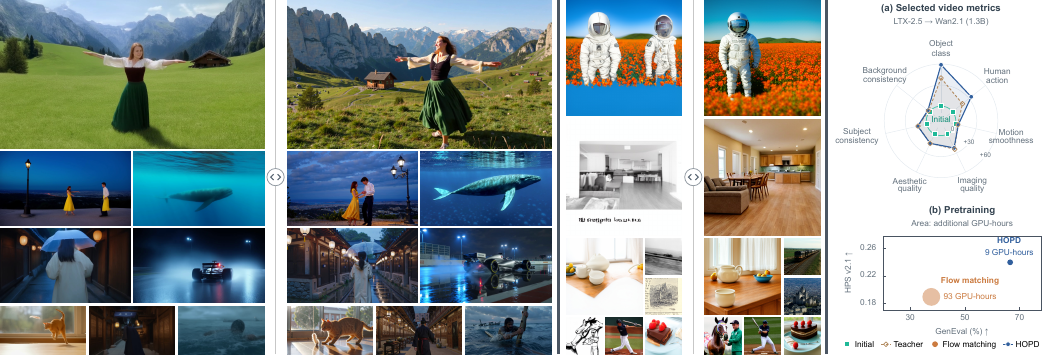}
    \caption{\textbf{HOPD for pre- and post-training.}
    Each side-by-side comparison shows student outputs before (left) and after (right) HOPD.
    \textbf{\textit{Left}}: Video frames from \underline{Wan2.1-1.3B} before and after distillation from LTX-2.5, with detailed metrics in panel (a) on the right.
    \textbf{\textit{Middle}}: Toy image model samples after 120k flow-matching updates and after \underline{600 additional} HOPD updates, with panel (b) comparing HOPD and standard training on GenEval and HPSv2.1 (marker area denotes additional GPU-hours).
    }
    \label{fig:teaser}
\end{figure*}

On-Policy Distillation (OPD)~\cite{agarwal2024policy} provides a useful starting point.
In language models, students learn from teacher feedback on self-generated sequences, commonly by matching conditional token distributions at student-generated prefixes. In a shared space, DiffusionOPD~\cite{li2026diffusionopd} extends this principle to diffusion models by matching teacher and student velocities along student-generated trajectories.
Cross-space distillation, on the other hand, typically requires additional machinery: ~\cite{nguyen2026cross} use a learned latent bridge and auxiliary attention-alignment guidance. Any-OPD~\cite{fu2026any} requires an extra teacher rollout for each student sample, followed by a separate global feature alignment step tailored to image generation.
This leaves a natural question: \emph{can the teacher distribution itself supervise a student across latent spaces while preserving the native student sampling schedule?}

Inspired by distribution matching~\cite{yin2024one,yin2024improved}, we compare generated distributions in teacher space without requiring step by step transitions.
This allows heterogeneous students to learn from teachers while retaining their own denoising dynamics.
The formulation also accommodates deterministic samplers, whose random initialization induces a distribution over outputs, and preserves the on-policy principle of learning from current student generations.

The central difficulty lies in propagating distributional supervision through long denoising trajectories, whereas full backpropagation is computationally prohibitive.  Even SOTA sparse backpropagation methods~\cite{liang2026leapalign,wang2026exploring} fail to maintain steady convergence in our experiments (e.g., see Figure~\ref{fig:cross_space_backprop}).
These limitations motivate \emph{Hands-on Policy Distillation} (HOPD), which propagates teacher-space supervision across selected denoising steps and outperforms all evaluated baselines. HOPD directly uses the student decoder followed by the teacher encoder as the differentiable codec bridge, avoiding the additional error introduced by the learned latent projector in~\cite{nguyen2026cross}.

To deliver the above mentioned hands-on guidance, we propose \emph{Additive Jump Backpropagation} (AJB), which reverses the design choice made by LeapAlign~\cite{liang2026leapalign} and FlowBP-Sparse~\cite{wang2026exploring} -- both methods preserve the \emph{exact} rollout endpoint and approximate its gradient. AJB, instead, \emph{approximates} the endpoint and computes exact local gradients of that approximation.
AJB also goes beyond the single-step prediction used in ReFL~\cite{xu2023imagereward} by combining multiple predictions with a provable bound on the expected endpoint error.  Although AJB is designed specifically for our distillation setting,  we were surprised to find that it outperforms all evaluated RL baselines at comparable backward budgets  (see Table~\ref{tab:additional_objectives}).

Our experiments show that HOPD considerably accelerates pretraining and delivers a sharp improvement in post-training metrics, see Figure~\ref{fig:teaser}. Beyond our distillation setting, AJB outperforms SOTA baselines in step distillation and reinforcement learning~(RL), demonstrating its potential to other objectives that require supervision at trajectory endpoints. Section~\ref{sec:experiments} presents the full comparisons.

Our contributions are as follows.
\begin{itemize}
    \item \textbf{Cross-space long-trajectory distillation.} 
    This formulation enables students to learn from teachers in different spaces while retaining their native sampling schedules, making supervision even applicable during pretraining.
    \item \textbf{Simple yet effective algorithm design.} HOPD matches student and teacher distributions in teacher space using only off-the-shelf differentiable tokenizers (e.g., VAEs) as the bridge, with no learned projector or attention regularization (e.g.,~\cite{nguyen2026cross}) and no adversarial loss (e.g.,~\cite{yin2024improved}).

   \item \textbf{Additive Jump Backpropagation with provable error bounds.}
    AJB uses a few selected predictions to approximate the rollout endpoint, then computes exact local gradients of that approximation. Additionally, the expected errors are shown to be bounded in terms of the number of selected steps and how much the velocity changes along the rollout.

    \item \textbf{Broad applicability across tasks.}
    Beyond our setting, experiments show that AJB also improves both step distillation and RL. These gains suggest that HOPD may have broader applications, with latent-to-pixel distillation offering at least one promising direction.
\end{itemize}

\section{Related Work}
\label{sec:related_work}

\subsection{Diffusion Distillation}
\label{sec:related_distillation}

Early work on diffusion distillation focused on reducing sampling steps through, e.g., progressive distillation~\cite{salimans2022progressive}, consistency distillation~\cite{song2023consistency,luo2023latent}, or trajectory straightening~\cite{liu2023instaflow, cai2026shortcutting}, just to name a few.  The most  closely related to our work is Distribution Matching Distillation (DMD)~\cite{yin2024one},  which trains a generator using the difference between teacher distribution and the distribution estimated from student. The original DMD objective can be unstable on its own and heavily relies on an auxiliary regression loss to stabilize training.  Follow-up work typically seeks to augment the training objective, for example, DMD2~\cite{yin2024improved} stabilizes training with an adversarial loss, while DMDR~\cite{jiang2026distribution} combines distribution matching with reward optimization.

Distillation, on the other hand, can also teach a diffusion model new skills.
DiffusionOPD~\cite{li2026diffusionopd}, Flow-OPD~\cite{fang2026flow}, and DanceOPD~\cite{zhou2026danceopd} transfer knowledge from specialized teachers by matching teacher-student velocities at student rollout states.
DanceOPD matches velocities directly, while DiffusionOPD derives a per-step transition-matching objective that reduces to velocity matching under compatible dynamics.
Flow-OPD turns the velocity discrepancy into a per-step reward for policy optimization.

\subsection{Cross-Space Distillation}
\label{sec:related_cross}

Nevertheless, most of the methods discussed above query the teacher directly at student states, which is only possible when the two models share the latent space.
~\cite{nguyen2026cross} extends DMD to cross-space one-step distillation. To stabilize latent alignment, they train an auxiliary bridge and require guidance on teacher--student attention alignment.
Any-OPD~\cite{fu2026any} aligns decoded student samples with their teacher-refined counterparts using frozen DINOv2 features~\cite{oquab2023dinov2}.
This requires an additional teacher rollout per sample, and matching a single global embedding per output may overlook fine-grained differences.  Moreover, extending this objective to video is challenging since frame-wise alignment alone cannot enforce temporal consistency.

By contrast, HOPD matches distributions across spaces through a carefully designed trajectory backpropagation algorithm, dispensing with the extra guidance described above, and using only native VAEs to bridge the two spaces.

\subsection{Direct Endpoint Backpropagation}
\label{sec:related_backprop}

HOPD backpropagates distributional feedback from rollout endpoints. This is closely related to diffusion RL with differentiable rewards on final samples. To reduce computational cost through the full trajectory,  ReFL~\cite{xu2023imagereward} evaluates the reward on a one-step endpoint prediction, while DRaFT-$K$~\cite{clark2024directly} evaluates the reward on the full rollout output and calculates gradients through only the last $K$ steps.
LeapAlign~\cite{liang2026leapalign} uses a $K$-leap surrogate, and FlowBP~\cite{wang2026exploring} explores how to select, weight, and couple rollout steps to construct a backward surrogate.  AJB, instead, uses cached rollout predictions to approximate the endpoint and backpropagates independently at selected steps.
\begin{figure*}[t]
    \centering
    \includegraphics[width=1.\textwidth]{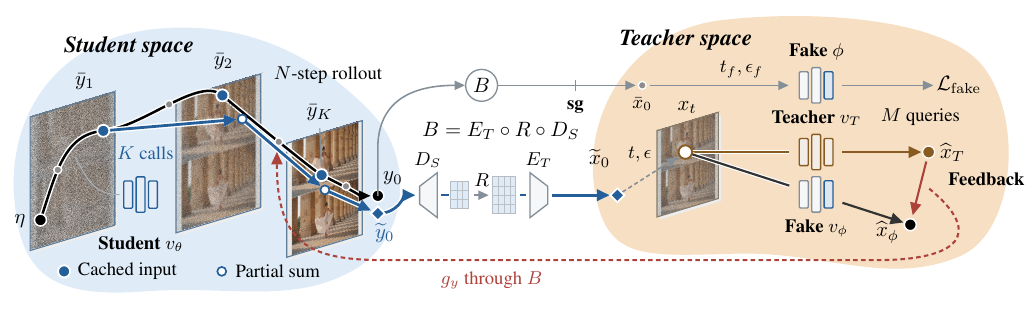}
    \caption{
   \textbf{Overview of HOPD.}
    AJB reconstructs the endpoint $\widetilde y_0$ from $K$ detached states selected from an $N$-step student rollout.
    The fixed differentiable bridge $B$ maps both endpoints into teacher space. The upper branch trains the fake scorer on the detached rollout endpoint ($\mathrm{sg}$ denotes stop-gradient), while the lower branch compares teacher and fake predictions on the reconstruction.
    The resulting feedback $g_y$ passes back through $B$, and AJB accumulates gradients independently at the selected steps.
    }
    \label{fig:framework}
\end{figure*}

\section{Method}
\label{sec:method}

HOPD supervises the distribution of student outputs in the teacher's representation (Figure~\ref{fig:framework}).
The student generates samples with its own multi-step sampler, and a fixed differentiable codec bridge maps them into teacher space.
An auxiliary score model learns from these samples to track the student's distribution.
Teacher--fake feedback then passes through the bridge, and Additive Jump Backpropagation uses it to update selected stages of the student's trajectory.

We use $y$ and $x$ for student- and teacher-space representations, respectively.
In Figure~\ref{fig:framework}, $y_0$ is the full rollout endpoint, $\bar y_1,\ldots,\bar y_K$ are detached intermediate states, and $\widetilde y_0$ is the AJB reconstruction.
Their teacher-space endpoints are $x_0=B(y_0)$ and $\widetilde x_0=B(\widetilde y_0)$, with $\bar x_0=\operatorname{sg}(x_0)$ used to train the fake model and $\operatorname{sg}$ denoting stop-gradient.
Here, $x_t$ is the noisy input, $\widehat x_T$ and $\widehat x_\phi$ are teacher and fake clean predictions, and $g_y$ is the feedback gradient at $\widetilde y_0$.
Student rollout time $\tau$ is distinct from teacher-space corruption time $t$.

We use $N$ rollout steps, $K$ selected steps for student backpropagation, and $M$ paired teacher and fake score queries per sample.
These counts satisfy $1\leq M\leq K\leq N$ under the query sampling rule below.

\subsection{Distribution Supervision in the Teacher Space}
\label{sec:method_dm}

We sample text conditions $c$ from the training prompt distribution, with student and teacher text encodings $c_S$ and $c_T$.
The student velocity model $v_\theta$ defines an $N$-step sampler $G_\theta$ that produces $y_0=G_\theta(\eta,c_S)$ from noise $\eta\sim\mathcal N(0,I_S)$.
The bridge gives $x_0=B(y_0)$ with conditional distribution $q_\theta^B(x_0\mid c)$.
The frozen teacher velocity model is $v_T$, and its clean reference distribution is $p_{T,0}(x_0\mid c)$.

At teacher evaluation time $t$, we use the linear Gaussian flow matching path~\cite{lipman2022flow}:
\begin{equation}
    x_t=(1-t)x_0+t\epsilon,
    \qquad \epsilon\sim\mathcal N(0,I_T),
    \label{eq:teacher_corruption}
\end{equation}
The corruption noise $\epsilon$ is independent of the student's initial noise $\eta$.
Applying this corruption to both clean distributions defines $q_{\theta,t}^B$ and $p_{T,t}$.
For a fixed evaluation-time distribution $\nu$, the conditional KL objective is:
\begin{equation}
    \mathcal L_{\mathrm{DM}}(\theta)
    =
    \mathbb E_{c,\,\eta,\,t\sim\nu,\,\epsilon}\!\left[
        \log
        \frac{q_{\theta,t}^B(x_t\mid c)}
        {p_{T,t}(x_t\mid c)}
    \right].
    \label{eq:conditional_dm}
\end{equation}
At fixed $c,t$, the expectation over $\eta,\epsilon$ is the KL between the corrupted student and teacher distributions.

The gradient of this objective contrasts teacher and student-distribution scores.
We use this contrast to form practical output feedback, then distribute it across selected generation stages with AJB.

\subsection{On-policy Cross-model Distillation}
\label{sec:method_cross_model}

\noindent\textbf{Differentiable bridge.}
For different latent spaces or resolutions, we decode the student endpoint, adjust its resolution when needed, and encode it with the teacher codec:
\begin{equation}
    B(y)=E_T\!\left(R(D_S(y))\right).
    \label{eq:codec_bridge}
\end{equation}
$D_S$ and $E_T$ are the student decoder and teacher encoder.
$R$ is a differentiable resolution transform in decoded space, or the identity when resolutions match.
The encoder uses its deterministic posterior mode, and frozen codecs preserve input gradients.
When the teacher and student share the same latent representation and generation resolution, $B$ is the identity mapping.

\noindent\textbf{Student distribution estimate.}
We approximate the student's teacher-space score with a fake velocity model $v_\phi$~\cite{yin2024one,lipman2022flow}.
We train its LoRA adapters~\cite{hu2021lora} while keeping the teacher backbone frozen.
Given a full student rollout, let $\bar x_0=\operatorname{sg}(B(y_0))$ be its detached teacher-space endpoint.
We sample $t_f\sim\nu_f$ from the fake-training time distribution and noise $\epsilon_f\sim\mathcal N(0,I_T)$ independently of $\eta$.
Its training objective is
\begin{equation}
    \mathcal L_{\mathrm{fake}}(\phi)
    =
    \mathbb E_{c,\,\eta,\,t_f,\,\epsilon_f}
    \frac{
        \|v_\phi(x_{t_f},c_T,t_f)-\epsilon_f+\bar x_0\|_2^2
    }{d_T},
    \label{eq:fake_fm}
\end{equation}
where $x_{t_f}=(1-t_f)\bar x_0+t_f\epsilon_f$ and $d_T$ is the number of teacher latent elements.
Only $\phi$ is updated by this loss.
The regression estimates the conditional mixture velocity of the bridged student distribution and thus its score.

\noindent\textbf{Teacher feedback.}
We define feedback for a generic clean teacher-space input $x_0$, using $\widetilde x_0$ in its place for AJB student updates.
Teacher and fake predictions share the same corrupted latent $x_t$, noise $\epsilon$, condition $c_T$, and evaluation time $t$.
The corresponding clean predictions are $\widehat x_T=x_t-tv_T(x_t,c_T,t)$ and $\widehat x_\phi=x_t-tv_\phi(x_t,c_T,t)$.
Both clean predictions depend on $(x_0,t,\epsilon)$ through the shared corrupted input $x_t$ and evaluation time $t$. We suppress these arguments for readability.
We normalize the teacher--fake difference to obtain distribution-matching gradient direction:
\begin{equation}
    g_{\mathrm{DM}}(x_0,t,\epsilon)
    =
    \frac{\widehat x_\phi-\widehat x_T}
    {\max\!\left(
        d_T^{-1}\|x_0-\widehat x_T\|_1,
        \delta_{\mathrm{norm}}
    \right)}.
    \label{eq:practical_dm_direction}
\end{equation}
Here $\delta_{\mathrm{norm}}$ is a positive numerical floor.

We average directions from $M$ query times $t_m$, with fresh independent noises $\epsilon_m\sim\mathcal N(0,I_T)$.
For each query, let $g_m=g_{\mathrm{DM}}(x_0,t_m,\epsilon_m)$ denote the supplied feedback direction.
We adopt the loss reformulation trick from DMD~\cite{yin2024one} to implement these directions using a non-negative stop-gradient surrogate:
\begin{equation}
    \mathcal L_{\mathrm{DM}}^{\mathrm{sur}}(x_0)
    =
    \frac{1}{2Md_T}
    \sum_{m=1}^{M}
    \left\|
        x_0-\operatorname{sg}\!\left(x_0-g_m\right)
    \right\|_2^2.
    \label{eq:student_surrogate}
\end{equation}
The surrogate in Eq.~\eqref{eq:student_surrogate} is non-negative and yields the desired gradient,
$\nabla_{x_0}\mathcal L_{\mathrm{DM}}^{\mathrm{sur}}=\frac{1}{Md_T}\sum_m g_m$.
Both teacher and fake score models are queried without retaining their computation graphs, so the resulting feedback directions $g_m$ and their normalization are treated as constants during backpropagation.

\subsection{Additive Jump Backpropagation}
\label{sec:method_cached}

\begin{figure}[t]
    \centering
    \includegraphics[width=0.6\columnwidth]{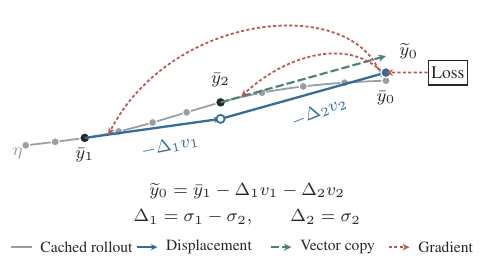}
    \caption{
    AJB reconstructs $\widetilde y_0$ by summing interval-weighted displacements from $\bar y_1$ and $\bar y_2$. The open vertex marks the partial sum, and the \underline{green dashed arrow} copies the second displacement. \underline{Red paths} carry shared feedback to both velocity evaluations, while the \underline{gray rollout} is detached.
    }
    \label{fig:ajb_construction}
\end{figure}

AJB uses a shared output reconstruction to supervise multiple generation stages within a limited backward budget (Figure~\ref{fig:ajb_construction}).
We form this output by adding interval displacements predicted from states on the student's own rollout.

\noindent\textbf{Endpoint reconstruction.}
We generate an $N$-step Euler rollout on the student's time grid $\tau_0>\cdots>\tau_N$ without retaining its computation graph.
Starting from $y_{\tau_0}=\eta$, the updates are
\begin{equation}
    y_{\tau_{n+1}}
    =
    y_{\tau_n}
    -(\tau_n-\tau_{n+1})
    v_\theta(y_{\tau_n},c_S,\tau_n).
    \label{eq:student_rollout}
\end{equation}
We select $K$ distinct indices $i_1<\cdots<i_K$ uniformly from $\{0,\ldots,N-1\}$.
Let $\sigma_j=\tau_{i_j}$ and $\bar y_j=\operatorname{sg}(y_{\tau_{i_j}})$, where $j$ indexes the selected states rather than rollout time.
We use the velocity at each $\bar y_j$ to approximate the displacement over the interval to the next selected time.
The last interval extends to the clean endpoint, so we set $\sigma_{K+1}=0$ and $\Delta_j=\sigma_j-\sigma_{j+1}$.
Summing these displacements from the first selected state gives
\begin{equation}
    \widetilde y_0
    =
    \bar y_1-
    \sum_{j=1}^{K}
    \Delta_j v_\theta(\bar y_j,c_S,\sigma_j).
    \label{eq:cached_endpoint}
\end{equation}
The interval-weighted sum approximates the full rollout endpoint using the selected velocities.
At $K=N$, Eq.~\eqref{eq:cached_endpoint} recovers that endpoint exactly under deterministic replay.

\begin{algorithm}[t]
    \caption{HOPD training with multiple teachers}
    \label{alg:hopd}
    \small
    \begin{algorithmic}[1]
        \Require Student $\theta$, $n$ frozen teachers $\{v_{T_a}\}$ that may use different latent spaces
        \Require Teacher-specific bridges $B_a$, fake models $v_{\phi_a}$, and prompt distributions $\mathcal D_a$
        \Require Rollout steps $N$, replay steps $K$, feedback queries $M$, fake-update ratio $r$
        \While{training}
            \For{$\ell=1,\ldots,r$}
                \For{$a=1,\ldots,n$}
                    \State Sample prompts from $\mathcal D_a$ and initial noise
                    \State Run $N$ student steps without gradients, caching $K$ selected states and endpoint $y_0$
                    \State Compute the fake loss on $\operatorname{sg}(B_a(y_0))$ using Eq.~\eqref{eq:fake_fm}
                \EndFor
                \State Update the fake models using their respective losses
            \EndFor
            \State Clear student gradients
            \For{$a=1,\ldots,n$}
                \State Reconstruct $\widetilde y_0$ from teacher $a$'s latest cache without gradients (Eq.~\eqref{eq:cached_endpoint})
                \State Obtain detached teacher--fake feedback from $M$ queries at $\widetilde x_0=B_a(\widetilde y_0)$
                \State Compute and detach $g_y=\nabla_{\widetilde y_0}\mathcal L_{\mathrm{DM},a}^{\mathrm{sur}}(\widetilde x_0)$ using Eq.~\eqref{eq:student_surrogate}
                \For{$j=1,\ldots,K$}
                    \State Recompute $v_\theta(\bar y_j,c_S,\sigma_j)$ and backpropagate $-\Delta_jg_y/n$
                \EndFor
            \EndFor
            \State Update $\theta$ once using the accumulated gradients
        \EndWhile
    \end{algorithmic}
\end{algorithm}

\begin{theorem}[Upper bound on endpoint approximation]
\label{thm:ajb_endpoint}
Fix an Euler rollout and let $v_n=v_\theta(y_{\tau_n},c_S,\tau_n)$ and $h_{\max}=\max_n(\tau_n-\tau_{n+1})$.
Assume $\|v_n-v_m\|\leq L|\tau_n-\tau_m|$ for all $0\leq m,n<N$, where $L\geq0$ is a constant independent of the selected indices.
Uniformly selecting $K$ distinct rollout indices $\mathcal I$ gives
\begin{equation}
    \mathbb E_{\mathcal I}\!\left[\|\widetilde y_0-y_0\|\right]
    \leq \frac{L(Nh_{\max})^2}{K+1}.
    \label{eq:ajb_expected_endpoint_bound}
\end{equation}
\end{theorem}
For a fixed rollout, increasing the replay budget $K$ tightens the bound on endpoint reconstruction error.
The proof is provided in Appendix~\ref{sec:supp_dm_ajb}.

\noindent\textbf{Shared feedback and local updates.}
We train the fake model on full rollout endpoints $y_0$.
For student updates, we evaluate feedback at $\widetilde x_0=B(\widetilde y_0)$ and propagate it through the bridge to obtain $g_y=\nabla_{\widetilde y_0}\mathcal L_{\mathrm{DM}}^{\mathrm{sur}}(\widetilde x_0)$.
Applying the chain rule to Eq.~\eqref{eq:cached_endpoint} while holding the cached states, selected indices, and sampled queries fixed gives
\begin{equation}
    \nabla_\theta\mathcal L_{\mathrm{DM}}^{\mathrm{sur}}
    =
    -\sum_{j=1}^{K}
    \Delta_j
    \left(
        \partial_\theta
        v_\theta(\bar y_j,c_S,\sigma_j)
    \right)^\top g_y.
    \label{eq:cached_gradient}
\end{equation}
Each selected velocity receives the shared gradient at the reconstructed endpoint, weighted by its interval length.
Since the cached inputs are detached, the sum contains only local parameter gradients and omits cross-step state derivatives.

The fake model learns from full rollout outputs, while AJB evaluates feedback at reconstructed endpoints.
The following result bounds the ideal gradient discrepancy introduced by this mismatch.

\begin{theorem}[Upper bound on gradient approximation]
\label{thm:ideal_feedback_gradient}
Freeze the rollout caches at the current parameters $\theta_\star$ and fix the query grid.
Let $g_{\mathrm{rec}}$ and $g_{\mathrm{full}}$ be the ideal distribution-matching gradients at $\theta_\star$ through the same cached reconstruction, using the exact scores of the reconstructed and full-rollout distributions, respectively.
Under the regularity and smoothness assumptions in Appendix~\ref{sec:supp_dm_ajb},
\begin{equation}
    \|g_{\mathrm{rec}}-g_{\mathrm{full}}\|
    \leq
    \frac{\sqrt{\beta\kappa}\,L_B\bar L(Nh_{\max})^2}{K+1}.
    \label{eq:ideal_feedback_gradient_bound}
\end{equation}
The constants are defined in the appendix and are independent of $K$.
\end{theorem}

Together, Theorems \ref{thm:ajb_endpoint} and \ref{thm:ideal_feedback_gradient} show how increasing $K$ improves the reconstruction guarantee and controls the resulting mismatch in ideal feedback gradients.

After computing $g_y$, we release the bridge graph.
We then recompute the selected velocities one at a time, backpropagating $-\Delta_j g_y$ through each evaluation and accumulating the parameter gradients before a single student update.
This schedule retains only one student evaluation graph at a time and separates the backward budget $K$ from the rollout length $N$.


Algorithm~\ref{alg:hopd} summarizes training.
Each loop performs $r$ fake updates on fresh student rollouts, followed by one student update using the latest cache.
The $M$ query times are sampled without replacement from the $K$ selected times, with independent corruption noise.
Student parameters, conditioning, and guidance remain fixed between rollout and replay.
For multi-teacher image training, the shared student receives task-specific teacher feedback on the corresponding prompt batches.


\section{Experiments}
\label{sec:experiments}

\subsection{Setup}
\label{sec:experiment_setup}

\noindent\textbf{Models used.}
For quantitative video experiments, we train the same Wan2.1-1.3B~\cite{wan2025wan} student with either LTX-2.5-22B Dev~\cite{hacohen2026ltx} or Wan2.1-14B as the teacher.
The main-paper qualitative video comparisons also use LTX-2.5.
For image experiments, we use SD3.5-M~\cite{esser2024scaling} as the student, with cross-space supervision from FLUX.1-dev~\cite{bfl2024flux1dev} or same-space supervision from three SD3.5 experts for composition, text rendering, and aesthetics.
We also use SD3.5-M for RL and few-step distillation.
For pretraining continuation, we train a 1.02B student DiT with frozen pretrained text encoders and codecs, using FLUX.2-klein-base-4B~\cite{bfl2026flux2kleinbase4b} as the teacher.
\begin{table*}[b!]
  \centering
  \caption{Video transfer from LTX-2.5 (22B) and Wan (14B) to Wan2.1-1.3B. After 800 student updates, HOPD students (EMA, CFG 1) improve 12/14 and 13/14 comparable dimensions, respectively. Reported gains over initialization use CFG 3.5 as the reference. Outputs are $256{\times}448$ ($\dagger$: $384{\times}672$ teacher references). All models use 25 Euler steps with model-specific guidance (Appendix~\ref{sec:supp_video}). VBench scores are scaled by 100 ($\uparrow$). Bold/underline mark best/second-best at $256{\times}448$, excluding TF and CL with different valid subsets. SC/BC: subject/background consistency, TF: temporal flickering, MS: motion smoothness, DD: dynamic degree, AQ/IQ: aesthetic/imaging quality, OC: object class, MO: multiple objects, HA: human action, CL: color, SR: spatial relationship, SN: scene, AS/TS: appearance/temporal style, OVC: overall consistency.}
  \label{tab:video_transfer}
  \begingroup
  \fontsize{9}{10.5}\selectfont
  \setlength{\tabcolsep}{1.4pt}
  \renewcommand{\arraystretch}{1.06}
  \resizebox{\linewidth}{!}{%
  \begin{tabular}{@{}lr*{16}{r}@{}}
    \toprule
    Model & CFG & SC & BC & TF & MS & DD & AQ & IQ & OC & MO & HA & CL & SR & SN & AS & TS & OVC \\
    \midrule
    LTX-2.5$^{\dagger}$ & 3 & 96.74 & 94.99 & 98.15 & 97.97 & 56.94 & 59.65 & 72.63 & 64.79 & 24.09 & 66.00 & 79.43 & 49.43 & 12.14 & 19.84 & 21.38 & 21.98 \\
    Wan14B$^{\dagger}$ & 3.5 & 94.71 & 97.68 & 98.74 & 97.26 & 72.22 & 63.15 & 67.12 & 86.71 & 63.87 & 83.00 & 89.42 & 71.02 & 27.69 & 24.44 & 24.34 & 26.49 \\
    \midrule
    LTX-2.5 & 3 & 95.38 & 93.92 & 98.30 & 98.21 & 54.17 & 55.93 & \underline{70.36} & 45.49 & 14.10 & 69.00 & 84.92 & 22.53 & 8.07 & 20.17 & 20.34 & 20.22 \\
    Wan14B & 3.5 & 94.88 & \textbf{97.36} & 99.43 & \underline{98.29} & 81.94 & 57.57 & 60.17 & \underline{82.04} & 49.01 & \textbf{84.00} & 92.55 & \textbf{64.42} & \underline{25.36} & \textbf{23.59} & \textbf{25.67} & \textbf{26.29} \\
    \addlinespace[2pt]
    Wan1.3B init & 1 & 78.12 & 92.15 & 94.65 & 92.82 & \underline{88.89} & 34.13 & 32.99 & 5.85 & 0.23 & 9.00 & 64.40 & 8.99 & 0.94 & 21.21 & 13.39 & 13.08 \\
    Wan1.3B init & 3.5 & 84.24 & 93.39 & 99.10 & 94.49 & 86.11 & 45.03 & 48.72 & 24.84 & 10.44 & 48.00 & 88.04 & 29.42 & 14.90 & \underline{22.35} & 21.85 & 21.98 \\
    \textbf{Wan1.3B (LTX)} & 1 & \textbf{97.25} & \underline{96.37} & 99.20 & \textbf{98.74} & 73.61 & \textbf{59.64} & \textbf{70.53} & \textbf{83.70} & \textbf{63.34} & \underline{82.00} & 80.51 & \underline{55.76} & \textbf{29.07} & 18.74 & 24.42 & 24.74 \\
    \textbf{Wan1.3B (Wan14B)} & 1 & \underline{95.64} & 95.69 & 99.02 & 97.25 & \textbf{91.67} & \underline{58.52} & 66.98 & 80.22 & \underline{63.03} & 81.00 & 85.51 & 55.03 & 24.78 & 20.48 & \underline{24.45} & \underline{24.94} \\
    \bottomrule
  \end{tabular}%
  }
  \endgroup
\end{table*}

\noindent\textbf{Training configurations.}
We use \(N/K/M=25/5/5\) for video, \(20/8/8\) for cross-space image, and \(25/6/6\) for same-space image distillation and pretraining continuation. See Appendix~\ref{sec:supp_experiments} for full settings.

\noindent\textbf{Evaluation.}
We evaluate image preference and prompt alignment with Aesthetic, HPSv2.1~\cite{wu2023human}, PickScore~\cite{kirstain2023pick}, ImageReward~\cite{xu2023imagereward}, and CLIPScore~\cite{hessel2021clipscore,radford2021learning}.
We use GenEval~\cite{ghosh2023geneval} for composition and OCR similarity~\cite{li2026diffusionopd} and exact match for text rendering.
GenEval is the equal-weight average of six category accuracies.
HPS and ImageReward predict human preferences conditioned on the prompt using different learned scorers.
For videos, we report all 16 VBench~\cite{huang2024vbench} dimensions.
We report student optimizer updates and cumulative online training GPU-hours, including fake-model training where applicable.
Cost comparisons use the same GPU model and timing convention.
Table captions specify sampling, classifier-free guidance (CFG)~\cite{ho2022classifier}, and weight settings, including exponential moving average (EMA).
Appendix~\ref{sec:supp_experiments} provides full checkpoint results and implementation details.

\subsection{Post-Training Distillation}
\label{sec:experiment_main}

\begin{figure*}[t]
  \centering
  \includegraphics[width=\textwidth]{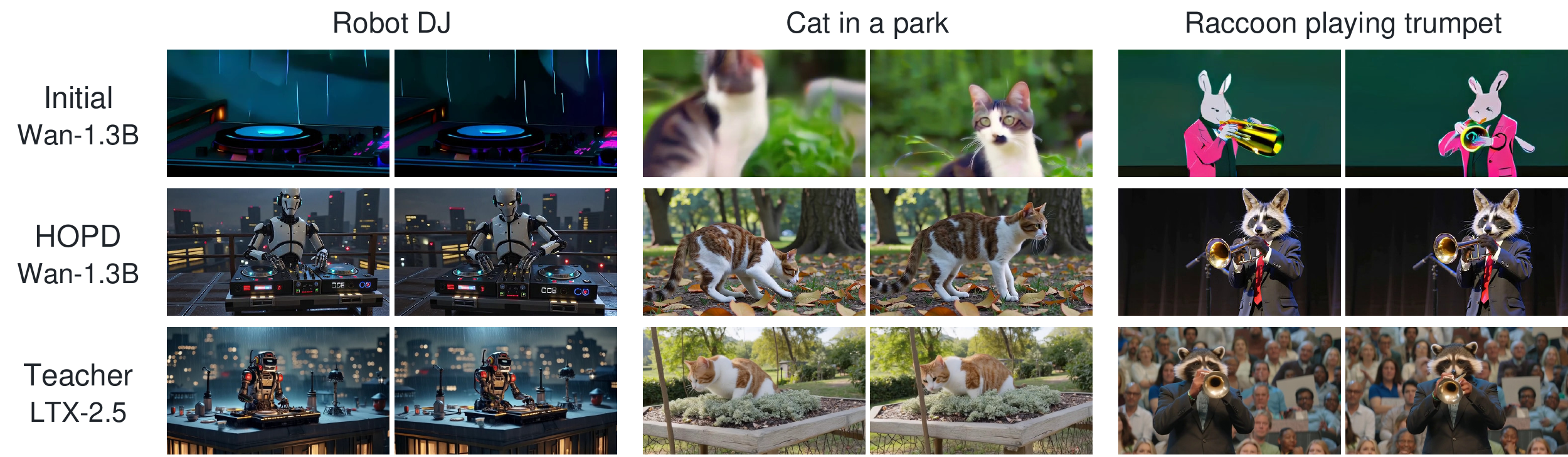}
  \caption{Video distillation from LTX-2.5 to Wan-1.3B. Rows compare the initial student, HOPD student, and teacher. Each case shows two matched frame indices across all three models.}
  \label{fig:body_comparison}
\end{figure*}

\noindent\textbf{Video distillation.}
After distillation, the student improves on 12 of 14 comparable VBench dimensions with LTX-2.5 and 13 of 14 with Wan14B, spanning visual quality, consistency, and semantic alignment.
Relative to the initial student, imaging quality increases by 21.81 and 18.25 points, and multiple-object scores increase by 52.90 and 52.59 points.
Under the reported inference settings at $256{\times}448$, the students also exceed their respective teacher references on 13 and 5 of these 14 dimensions, including imaging quality and multiple objects in both cases.
Appearance style remains below initialization for both students, and dynamic degree declines with LTX-2.5 supervision.
Figure~\ref{fig:body_comparison} compares the initial student, HOPD student, and LTX-2.5 teacher on three VBench prompts at matched temporal positions.

\begin{table}[t]
  \caption{Cross-space image distillation from FLUX.1-dev to SD3.5-Medium after 1,200 updates. HOPD uses EMA, 40 Euler steps, and CFG 3 for evaluation. Higher scores are better.}
  \label{tab:cross_space_transfer}
  \centering
  \begingroup
  \fontsize{9}{10.5}\selectfont
  \setlength{\tabcolsep}{2pt}
  \renewcommand{\arraystretch}{1.08}
  \begin{tabular*}{\linewidth}{@{\extracolsep{\fill}}lrrrr@{}}
    \toprule
    & \multicolumn{2}{c}{DrawBench} & \multicolumn{2}{c}{HPDv2} \\
    \cmidrule(lr){2-3}\cmidrule(l){4-5}
    Model & Aesth. & Pick & HPS & Pick \\
    \midrule
    Init. & 5.399 & 22.383 & 0.2865 & 22.407 \\
    Teacher & \textbf{5.708} & 22.807 & 0.3040 & 22.672 \\
    \textbf{HOPD} & 5.687 & \textbf{22.907} & \textbf{0.3090} & \textbf{22.941} \\
    \bottomrule
  \end{tabular*}
  \endgroup
\end{table}

\begin{table}[t]
  \caption{Multi-teacher distillation into SD3.5-Medium. Trained students use live weights, 25 Euler steps, and CFG 4.5. GenEval and OCR exact match (OCR-E) are percentages. Pick denotes DrawBench PickScore. Bold marks the best trained-student score.}
  \label{tab:multi_teacher_transfer}
  \centering
  \begingroup
  \fontsize{9}{10.5}\selectfont
  \setlength{\tabcolsep}{2pt}
  \renewcommand{\arraystretch}{1.08}
  \begin{tabular*}{\linewidth}{@{\extracolsep{\fill}}lrrrr@{}}
    \toprule
    Model & GPU-h & GenEval & OCR-E & Pick \\
    \midrule
    Init. & \multicolumn{1}{c}{\textemdash} & 65.91 & 13.06 & 22.401 \\
    Teachers & \multicolumn{1}{c}{\textemdash} & 95.11 & 68.47 & 23.986 \\
    DanceOPD & 94.89 & 94.09 & 70.04 & \textbf{23.998} \\
    DiffusionOPD & 114.19 & 89.85 & 69.16 & 23.859 \\
    \textbf{HOPD} & 81.54 & \textbf{95.57} & \textbf{71.12} & 23.909 \\
    \bottomrule
  \end{tabular*}
  \endgroup
\end{table}

\noindent\textbf{Cross-space image distillation.}
We next transfer capabilities from FLUX.1-dev to SD3.5-Medium across their different latent spaces (Table~\ref{tab:cross_space_transfer}).
After 1,200 updates, the student improves on all four reported metrics.
PickScore rises from 22.383 to 22.907 on DrawBench and from 22.407 to 22.941 on HPDv2, showing consistent preference improvements across both prompt sets.
HPDv2 HPS increases from 0.2865 to 0.3090, while the Aesthetic score improves from 5.399 to 5.687.
The resulting student scores higher than the teacher on HPS and both PickScores, while approaching the teacher's Aesthetic score of 5.708.
HOPD also outperforms our AnyOPD reproduction (Appendix~\ref{sec:supp_image_distillation}).
Together with LTX-to-Wan video distillation, this experiment shows that the same framework supports cross-space distillation in both modalities.

\begin{figure*}[t]
  \centering
  \includegraphics[width=1.\textwidth]{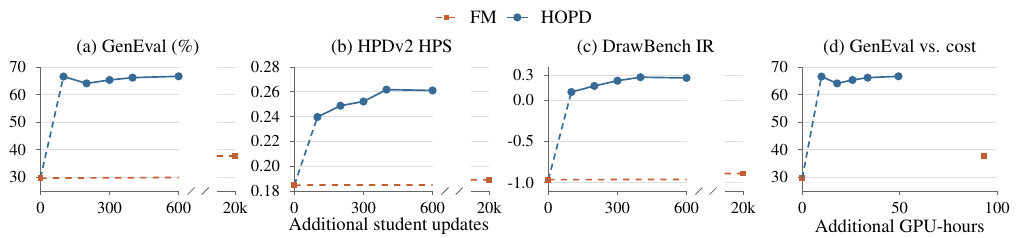}
  \vspace{-6pt}
  \caption{Distillation during FM pretraining. FM and HOPD share sampling settings, using live weights and CFG 3. (a--c) GenEval, HPS, and DrawBench ImageReward (IR) versus additional student updates. (d) GenEval versus additional GPU-hours from the shared FM checkpoint, including fake updates and warmup. Markers indicate evaluated checkpoints.}
  \label{fig:pretraining_stages}
  \vspace{-6pt}
\end{figure*}

\begin{figure*}[t]
  \centering
  \includegraphics[width=1.\textwidth]{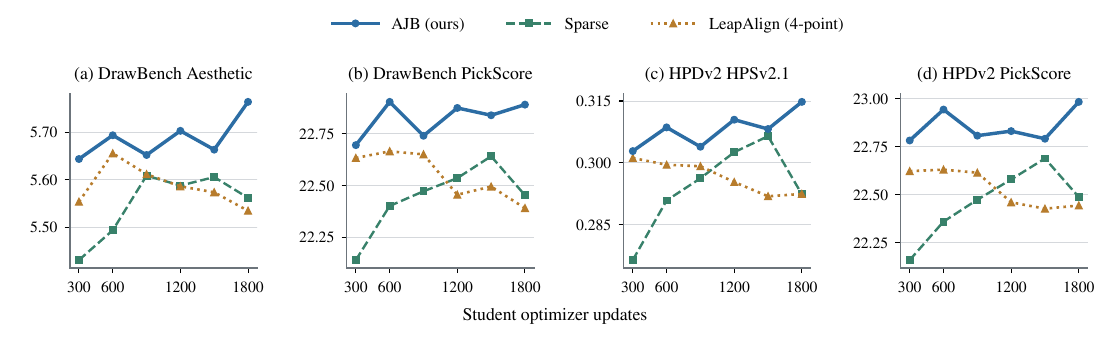}
  \caption{Trajectory backpropagation in cross-space distillation. All methods use $N/K/M=20/4/2$ and the same training recipe, with EMA evaluation at $512{\times}512$, 40 Euler steps, and CFG 3. Sparse denotes FlowBP-Sparse, and LeapAlign uses a four-point extension.}
  \label{fig:cross_space_backprop}
\end{figure*}

\noindent\textbf{Multi-teacher same-space image distillation.}
In the shared-space setting, we combine supervision from composition, text-rendering, and aesthetic experts to train a single student.
GenEval rises from 65.91\% to 95.57\%, and OCR exact match rises from 13.06\% to 71.12\% (Table~\ref{tab:multi_teacher_transfer}).
The student reaches the corresponding experts' scores on GenEval and OCR exact match (95.11\% and 68.47\%), while retaining a PickScore close to the aesthetic expert (23.909 versus 23.986).
Compared with DanceOPD~\cite{zhou2026danceopd} and DiffusionOPD, HOPD obtains higher GenEval and OCR exact match scores at a lower recorded training cost: 81.54 GPU-hours versus 94.89 and 114.19, respectively.

\subsection{Pretraining Distillation}
We first pretrain a 1B DiT~\cite{peebles2023scalable} from scratch on GPIC~\cite{chandrasegaran2026gpic} for 120k FM updates with a global batch size of 512.
Training uses images of varying aspect ratios with a target area of $256^2$ pixels.
We then continue from this checkpoint with either FM or HOPD. 
Both runs use GPIC training captions as prompts and are evaluated on held-out benchmark prompts.
See Figure~\ref{fig:teaser} for visualization.

At the shared starting checkpoint, the student produces recognizable content but has limited composition and visual quality, scoring 29.69\% on GenEval.
After 100 HOPD updates, we raise GenEval to 66.55\% and HPS to 0.2397, compared with 37.73\% and 0.1891 after 20k additional FM updates.
This continuation takes 9.85 GPU-hours including fake warmup, approximately 10.6\% of the 93.22 GPU-hours used by FM continuation (Figure~\ref{fig:pretraining_stages}(d)).
At both 100 and 600 updates, HOPD exceeds FM continuation on all evaluated metrics, covering composition, prompt alignment, and visual preference.

We find that composition improves rapidly, while visual preference benefits from further training (Figure~\ref{fig:pretraining_stages}(a--c)).
Most of the GenEval improvement occurs within the first 100 HOPD updates, after which the score stays between 64.06\% and 66.64\% through 600 updates.
HPS and DrawBench ImageReward continue to improve until 400 updates.
At 600 updates, HPS is 0.2611 and DrawBench ImageReward is 0.2683, compared with 0.2397 and 0.0979 at 100 updates.
The student thus retains its early composition gains as further training improves visual preference.

\subsection{Ablation Study}
\label{sec:experiment_ablation}

We examine how the backward and feedback budgets affect capability gains over training.

\begin{table*}[t]
  \centering
  \caption{Additional applications. (a) RL after 800 updates. Sparse denotes FlowBP-Sparse. (b) Four-step distillation after 400 updates. HPS, PickScore (Pick), and ImageReward (IR) use HPDv2. GenEval (GE) is in percent. NFE counts conditional and unconditional evaluations separately. Bold marks the best trained-student score shown.}
  \label{tab:additional_objectives}
  \begingroup
  \fontsize{9}{10.5}\selectfont
  \setlength{\tabcolsep}{1.8pt}
  \begin{minipage}[t]{\columnwidth}
    \centering
    \textbf{(a) RL}\par\vspace{3pt}
    \begin{tabular*}{\linewidth}{@{\extracolsep{\fill}}lrrrr@{}}
      \toprule
      Method & HPS & Pick & IR & GE \\
      \midrule
      Init. & 0.2892 & 22.471 & 0.979 & 64.09 \\
      ReFL & 0.4422 & 22.540 & 1.334 & 60.94 \\
      LeapAlign & 0.4142 & 22.771 & 1.413 & 63.58 \\
      Sparse & 0.4376 & 23.009 & 1.441 & 56.58 \\
      AJB ($K{=}4$) & \textbf{0.4517} & 22.783 & \textbf{1.511} & 62.02 \\
      AJB ($K{=}8$) & 0.4515 & \textbf{23.108} & 1.483 & \textbf{65.91} \\
      \bottomrule
    \end{tabular*}
    \vspace{10pt}
  \end{minipage}\hfill
  \begin{minipage}[t]{\columnwidth}
    \centering
    \textbf{(b) Few-step distillation}\par\vspace{3pt}
    \begin{tabular*}{\linewidth}{@{\extracolsep{\fill}}lrrrrr@{}}
      \toprule
      Method & NFE & GE & HPS & Pick & IR \\
      \midrule
      Teacher (4) & 8 & 48.05 & 0.2152 & 20.881 & 0.083 \\
      Teacher (25) & 50 & 66.45 & 0.2973 & 22.528 & 1.071 \\
      Teacher (50) & 100 & 67.67 & 0.2987 & 22.531 & 1.067 \\
      \midrule
      Full-DMD & 4 & 65.44 & 0.2959 & 22.305 & 1.088 \\
      DMD & 4 & 69.70 & 0.2943 & 22.181 & 1.044 \\
      HOPD & 4 & \textbf{72.12} & \textbf{0.3040} & \textbf{22.368} & \textbf{1.144} \\
      \bottomrule
    \end{tabular*}
  \end{minipage}
  \endgroup
\end{table*}

\noindent\textbf{Backpropagation strategies.}
We compare AJB with FlowBP-Sparse and a four-point extension of LeapAlign in FLUX.1-dev to SD3.5-M distillation, using a shared $N/K/M=20/4/2$ configuration.
Across six checkpoints from 300 to 1,800 student updates, AJB achieves higher Aesthetic scores, PickScore on both prompt sets, and HPSv2.1 (Figure~\ref{fig:cross_space_backprop}).
At 600 updates, AJB already exceeds both baselines' best recorded scores over the entire measured training window on these metrics.
Its HPS remains between 0.3028 and 0.3148 throughout the measured window, preserving the early capability gains as training continues.
This sustained quality advantage comes at comparable training cost: at 1,800 updates, AJB, Sparse, and LeapAlign use 66.73, 68.31, and 67.64 GPU-hours, respectively.
These gains support AJB's reconstruction-based update scheme.
We also track a DMD-based single-jump configuration~\cite{yin2024one,yin2024improved} that supervises a clean prediction from one selected rollout state, using distribution matching without a GAN loss.
At 300 updates, this $20/1/1$ configuration has HPDv2 HPS 0.3030, close to HOPD's 0.3028.
Its quality deteriorates later in training: by 1,800 updates, HPS falls to 0.1912, while HOPD ($20/4/2$) reaches 0.3148.

\begin{table}[ht]
  \centering
  \caption{Effect of $N/K/M$ in cross-space image distillation. All runs use 1,200 student updates and otherwise share the training recipe. Pick and Aesth. denote PickScore and Aesthetic. Higher scores are better. Bold marks the best score in each column.}
  \label{tab:budget_ablation}
  \begingroup
  \fontsize{9}{10.5}\selectfont
  \setlength{\tabcolsep}{2pt}
  \renewcommand{\arraystretch}{1.08}
  \begin{tabular*}{\linewidth}{@{\extracolsep{\fill}}lrrrr@{}}
    \toprule
    & \multicolumn{2}{c}{HPDv2} & \multicolumn{2}{c}{DrawBench} \\
    \cmidrule(lr){2-3}\cmidrule(l){4-5}
    $N/K/M$ & HPS & Pick & Aesth. & Pick \\
    \midrule
    20/8/8 & 0.3090 & \textbf{22.941} & 5.687 & \textbf{22.907} \\
    20/8/2 & 0.3043 & 22.823 & \textbf{5.734} & 22.699 \\
    20/4/4 & 0.2974 & 22.652 & 5.675 & 22.654 \\
    20/4/2 & \textbf{0.3105} & 22.831 & 5.703 & 22.875 \\
    10/8/2 & 0.2999 & 22.770 & 5.657 & 22.637 \\
    \bottomrule
  \end{tabular*}
  \endgroup
\end{table}

\noindent\textbf{Rollout length and supervision budgets.}
We vary rollout length $N$, backward evaluations $K$, and feedback queries $M$ in Table~\ref{tab:budget_ablation}.
Increasing $N$ from 10 to 20 at fixed $K=8$ and $M=2$ improves all four metrics.
A longer forward rollout thus improves distillation performance without increasing the number of backward evaluations or feedback queries.
The $20/4/2$ configuration achieves the highest HPS and PickScores close to $20/8/8$ with fewer backward evaluations and queries.
Increasing $K$ or $M$ does not consistently improve quality, so their allocation matters as well as the total budget.

\begin{table}[t]
  \centering
  \caption{Feedback endpoint in cross-space distillation at 1,200 student updates. Both variants use $N/K/M=20/4/2$ and AJB's interval-weighted backward construction. Feedback is computed at the reconstruction $\widetilde y_0$ or the full rollout endpoint $y_0$. IR and Pick denote ImageReward and PickScore. Higher scores are better.}
  \label{tab:feedback_endpoint}
  \begingroup
  \fontsize{9}{10.5}\selectfont
  \setlength{\tabcolsep}{1.5pt}
  \renewcommand{\arraystretch}{1.08}
  \begin{tabular*}{\linewidth}{@{\extracolsep{\fill}}l*{6}{r}@{}}
    \toprule
    & \multicolumn{3}{c}{DrawBench} & \multicolumn{3}{c}{HPDv2} \\
    \cmidrule(lr){2-4}\cmidrule(l){5-7}
    Endpoint & Aesth. & IR & Pick & HPS & Pick & IR \\
    \midrule
    $y_0$ & 5.5595 & 0.8492 & 22.4853 & 0.29540 & 22.6157 & 1.1228 \\
    $\widetilde y_0$ & \textbf{5.7026} & \textbf{1.0063} & \textbf{22.8747} & \textbf{0.31046} & \textbf{22.8312} & \textbf{1.1730} \\
    \bottomrule
  \end{tabular*}
  \endgroup
\end{table}

\noindent\textbf{Feedback on the shared reconstruction.}
We test whether feedback should be evaluated on the reconstruction or the full rollout output.
In the full-output variant, the forward pass uses $y_0$, while the backward pass uses the AJB reconstruction $\widetilde y_0$.
Both variants use $N/K/M=20/4/2$.
Feedback at the reconstruction gives higher scores on all six metrics at each of four evaluated checkpoints from 300 to 1,200 student updates~(Appendix~\ref{sec:supp_exp_feedback_end}).
At the final checkpoint, HPDv2 HPS is 0.31046 versus 0.29540~(Table~\ref{tab:feedback_endpoint}).
These gains support using the same reconstruction for feedback and local updates.

\noindent\textbf{Quality and training cost.}
For same-space distillation, we compare HOPD with Full-DMD, which differentiates the full sampling trajectory.
HOPD reaches 95.57\% GenEval and 71.12\% OCR exact match in 81.54 GPU-hours, compared with 92.31\% and 31.93\% in 101.12 GPU-hours for Full-DMD.
They use $K=6$ for 1,700 student updates and $K=25$ for 900 updates, respectively.

\noindent\textbf{Feedback query times.}
In same-space image distillation, querying scores at the selected student rollout times improves all four evaluated metrics compared with sampling query times independently. GenEval rises from 92.79\% to 95.57\%, and OCR similarity from 84.25\% to 95.82\%.

\subsection{Further Experiments}

\noindent\textbf{RL.}
We also apply AJB to multi-step generation with HPSv2.1 as the differentiable reward for all methods (Table~\ref{tab:additional_objectives}(a)).
After 800 updates, AJB with $K=8$ reaches 0.4515 HPS and 65.91\% GenEval, compared with 0.4422 and 60.94\% for ReFL~\cite{xu2023imagereward}.

\noindent\textbf{Few-step distillation.}
After 400 updates, four-step HOPD reaches 72.12\% GenEval, versus 65.44\% for Full-DMD and 69.70\% for DMD (Table~\ref{tab:additional_objectives}(b)).
We also outperform both baselines on HPS, PickScore, and ImageReward.

\section{Conclusion and Future Work}
\label{sec:conclusion}

HOPD transfers knowledge across spaces while preserving the native student sampling schedule. AJB makes long rollouts practical for training by backpropagating independently through selected steps. Future work could improve knowledge transfer through adaptive step selection and targeted teacher feedback, or apply HOPD to recover quality after pruning or quantization.

Recent work has renewed interest in pixel space diffusion~\cite{li2026back,chen2026dip,yu2026pixeldit}.
At matched compute, however, large-scale pixel-space pretraining from scratch converges far more slowly than in the latent-space, as reported in~\cite{jiang2026empirical}.
HOPD could potentially ease this pain by encoding pixel-space student outputs into teacher space and using scores from a pretrained latent teacher to guide early training.

{
    \small
    \bibliographystyle{ieeenat_fullname}
    \bibliography{main}
}

\clearpage
\clearpage
\appendix
\setcounter{page}{1}
\renewcommand{\thepage}{S\arabic{page}}
\begin{center}
  \Large\sffamily\bfseries\thetitle\\[0.5em]
  Appendix
\end{center}
\suppressfloats[t]
\setcounter{table}{0}
\renewcommand{\thetable}{S\arabic{table}}
\renewcommand{\theHtable}{supp.\arabic{table}}
\setcounter{figure}{0}
\renewcommand{\thefigure}{S\arabic{figure}}
\renewcommand{\theHfigure}{supp.\arabic{figure}}
\makeatletter
\setlength{\@dblfptop}{0pt}
\makeatother
\renewcommand{\dbltopfraction}{0.85}
\renewcommand{\dblfloatpagefraction}{0.75}
\renewcommand{\textfraction}{0.15}

\section{Additional Experimental Details}
\label{sec:supp_experiments}

Image evaluation uses 200 DrawBench~\cite{saharia2022photorealistic} prompts, 400 HPDv2~\cite{wu2023human} prompts, 553 GenEval prompts~\cite{ghosh2023geneval}, and 1,018 OCR prompts~\cite{liu2025flowgrpotrainingflowmatching}.
We generate one image per prompt, with fixed random seeds shared across the methods in each comparison.
All methods are evaluated using the same benchmark prompts and scorers under the settings specified below.
GenEval reports the equal-weight average of six category accuracies.
Our CLIP score uses ViT-L/14 image--text similarity logits, computed as the cosine similarity of normalized embeddings multiplied by the model's learned logit scale.
We use AdamW for student and fake-model updates.
Student LoRA adapters use rank 32 and alpha 64.
Table~\ref{tab:experiment_setup} summarizes the main training configurations.

\begin{table*}[tp]
  \centering
  \caption{Main HOPD configurations. Resolutions refer to student outputs. Updates count student steps, $r$ is the number of fake updates per student step, and $\eta_S$ and $\eta_F$ are the student and fake learning rates. The PDMD column records whether feedback projection is enabled (Sec.~\ref{sec:supp_pdmd}). For RL, $M$, $r$, and PDMD are not applicable.}
  \label{tab:experiment_setup}
  \begingroup
  \fontsize{9}{10.5}\selectfont
  \setlength{\tabcolsep}{2pt}
  \begin{tabular*}{\linewidth}{@{\extracolsep{\fill}}lrrrrclr@{}}
    \toprule
    Setting & $N/K/M$ & $r$ & $\eta_S$ & $\eta_F$ & PDMD & Tuning & Updates \\
    \midrule
    Video $256{\times}448$ & 25/5/5 & 3 & $10^{-4}$ & $5{\times}10^{-5}$ & On & LoRA & 800 \\
    Cross-space $512^2$ & 20/8/8 & 3 & $10^{-4}$ & $10^{-5}$ & On & LoRA & 1,200 \\
    Same-space $512^2$ & 25/6/6 & 2 & $10^{-4}$ & $10^{-5}$ & On & LoRA & 1,700 \\
    After FM $256^2$ & 25/6/6 & 3 & $2{\times}10^{-5}$ & $2{\times}10^{-5}$ & On & Full & 100--600 \\
    RL $512^2$ & $25/\{4,8\}/\text{--}$ & -- & $10^{-5}$ & -- & n/a & Full & 800 \\
    Few-step $512^2$ & 4/2/2 & 5 & $2{\times}10^{-5}$ & $10^{-5}$ & Off & Full & 400 \\
    \bottomrule
  \end{tabular*}
  \endgroup
\end{table*}

\subsection{Video Distillation}
\label{sec:supp_video}

\begin{figure*}[tp]
  \centering
  \includegraphics[width=\textwidth]{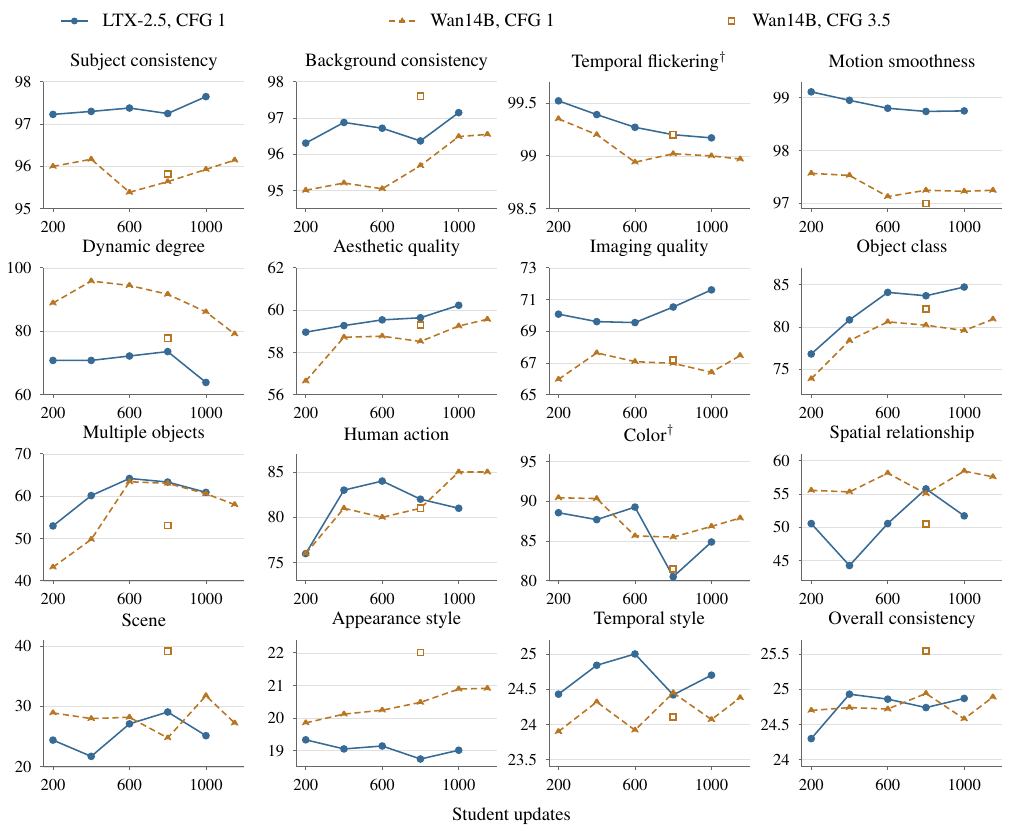}
  \caption{Video distillation from LTX-2.5 and Wan14B across training steps.
  Both teachers distill the same Wan2.1-1.3B student, evaluated with EMA weights.
  Panels show all 16 VBench dimensions multiplied by 100, with separate vertical scales.
  Lines connect CFG 1 evaluations. Both 800-update students appear in Table~\ref{tab:video_transfer}.
  Hollow squares show the Wan14B student's CFG 3.5 evaluation at 800 updates.
  Temporal flickering and color ($\dagger$) use model-dependent filtered subsets.}
  \label{fig:video_checkpoint_dynamics}
\end{figure*}

For Table~\ref{tab:video_transfer}, both students use OpenVid prompts~\cite{nan2025openvid}, a global batch size of 16, student CFG 1, and teacher feedback at $384{\times}672$.
LTX-2.5 supervision uses CFG 3, STG scale 1 at block 28, rescale 0.7, and the model's long negative prompt. Wan14B supervision uses CFG 3.5.

Evaluation generates one video for each of 944 prompts with the same seed, 73 frames, 25 Euler steps, and an empty negative prompt.
Student outputs have a resolution of $256{\times}448$.
The trained students use EMA weights after 800 student updates (global step 3,200), with CFG 1.
Table~\ref{tab:video_transfer} includes teachers at both $256{\times}448$ and $384{\times}672$.
Wan models use their native schedule with shift 12. LTX-2.5 Dev uses its official LTX2 schedule and video-only single-stage pipeline, retaining CFG 3, STG scale 1, and rescale 0.7.
The 25 solver steps require 75 network evaluations for LTX-2.5, 50 for Wan at CFG 3.5, and 25 for Wan at CFG 1.
All videos are saved at 16 FPS without temporal resampling. LTX-2.5 uses native 24 FPS conditioning.

VBench filters temporal flickering (TF) and color (CL) samples separately for each model, so their scores cover different valid subsets.
All 16 dimension scores are raw values multiplied by 100. We do not report an aggregate VBench score.

\paragraph{Training dynamics.}
Figure~\ref{fig:video_checkpoint_dynamics} tracks the two students across training steps.
At all five matched CFG 1 steps, LTX-2.5 supervision yields higher subject consistency, imaging quality, and motion smoothness, while Wan14B supervision yields greater dynamic degree.
For LTX-2.5, aesthetic and imaging quality improve from 800 to 1,000 student updates, while dynamic degree falls from 73.61 to 63.89.
Additional training therefore involves trade-offs across dimensions rather than uniform gains.
The Wan14B student's CFG 3.5 evaluation at 800 updates improves scene score but reduces dynamic degree relative to CFG 1.

\subsection{Distillation During Pretraining}
\label{sec:supp_pretraining_continuation}

\begin{table*}[t]
  \centering
  \caption{Complete results for distillation from partial FM pretraining. Extra and GPU-h denote additional student updates and training cost from the shared FM checkpoint. Evaluation uses $256{\times}256$ outputs and 50 native Euler steps. FM and HOPD are compared at CFG 3, with HOPD at CFG 1 also reported. GE denotes GenEval in percent. Pick, IR, CLIP, and Aesth. denote PickScore, ImageReward, CLIP ViT-L/14 similarity logits, and Aesthetic. Higher scores are better.}
  \label{tab:pretraining_continuation_full}
  \begingroup
  \fontsize{9}{10.5}\selectfont
  \setlength{\tabcolsep}{2pt}
  \renewcommand{\arraystretch}{1.08}
  \begin{tabular*}{\linewidth}{@{\extracolsep{\fill}}lrrrrrrrrrrr@{}}
    \toprule
    & & & & & \multicolumn{3}{c}{HPDv2} & \multicolumn{4}{c}{DrawBench} \\
    \cmidrule(lr){6-8}\cmidrule(l){9-12}
    Method & Extra & GPU-h & CFG & GE & HPS & Pick & IR & Pick & IR & CLIP & Aesth. \\
    \midrule
    FM checkpoint & 0 & 0 & 3 & 29.69 & 0.1848 & 19.5524 & -0.4862 & 20.1405 & -0.9622 & 23.1429 & 4.0438 \\
    FM continued & 20k & 93.22 & 3 & 37.73 & 0.1891 & 19.5856 & -0.3901 & 20.1754 & -0.8877 & 23.3539 & 4.0202 \\
    \midrule
    HOPD & 100 & 9.85 & 1 & 48.16 & 0.2291 & 20.2115 & 0.1723 & 20.7744 & -0.2344 & 25.0097 & 4.2149 \\
    HOPD & 100 & 9.85 & 3 & 66.55 & 0.2397 & 20.5349 & 0.5815 & 21.0849 & 0.0979 & 26.1491 & 4.4321 \\
    \addlinespace[2pt]
    HOPD & 200 & 17.89 & 1 & 50.08 & 0.2386 & 20.4349 & 0.2933 & 20.9000 & -0.1518 & 25.0069 & 4.3677 \\
    HOPD & 200 & 17.89 & 3 & 64.06 & 0.2488 & 20.6614 & 0.6331 & 21.1171 & 0.1714 & 26.0262 & 4.5565 \\
    \addlinespace[2pt]
    HOPD & 300 & 25.76 & 1 & 54.10 & 0.2422 & 20.5248 & 0.4104 & 20.9766 & -0.0669 & 25.6829 & 4.3751 \\
    HOPD & 300 & 25.76 & 3 & 65.30 & 0.2522 & 20.7368 & 0.7083 & 21.2054 & 0.2346 & 26.4934 & 4.6013 \\
    \addlinespace[2pt]
    HOPD & 400 & 33.54 & 1 & 52.23 & 0.2523 & 20.6913 & 0.4611 & 21.1452 & 0.0155 & 25.3936 & 4.6713 \\
    HOPD & 400 & 33.54 & 3 & 66.15 & 0.2618 & 20.8955 & 0.7543 & 21.3197 & 0.2766 & 26.4368 & 4.7569 \\
    \addlinespace[2pt]
    HOPD & 600 & 49.38 & 1 & 54.44 & 0.2531 & 20.6862 & 0.4461 & 21.2086 & 0.0923 & 25.3434 & 4.6914 \\
    HOPD & 600 & 49.38 & 3 & 66.64 & 0.2611 & 20.8600 & 0.7447 & 21.3163 & 0.2683 & 26.5151 & 4.7701 \\
    \bottomrule
  \end{tabular*}
  \endgroup
\end{table*}

The student DiT has 18 single-stream FLUX.2 blocks and is trained from random initialization on GPIC~\cite{chandrasegaran2026gpic}, with pretrained text encoders and codecs kept frozen.
During initial FM training, images are resized toward a target area of $256^2$ pixels while approximately preserving their original aspect ratios.
The shared intermediate checkpoint is obtained after 120k FM updates.
HOPD initializes the full 1.023B student from this checkpoint and uses teacher feedback without FM or GAN losses.
The teacher is FLUX.2-klein-base-4B.
During HOPD continuation, student samples are $256{\times}256$, and teacher feedback uses $512{\times}512$ through the differentiable bridge.

Table~\ref{tab:pretraining_continuation_full} reports the complete checkpoint results.
GPU-hours measure additional training cost from the shared intermediate FM checkpoint, including fake updates and warmup.
They exclude the shared initial FM training and the pretraining of the existing teacher.

\subsection{Image Distillation}
\label{sec:supp_image_distillation}

Cross-space image distillation uses FLUX.1-dev as the teacher and SD3.5-Medium as the student at $512{\times}512$.
We evaluate the trained cross-space students with 40 Euler steps and CFG 3.
The initial student reference in Table~\ref{tab:cross_space_transfer} uses CFG 4.5 on DrawBench and 3 on HPDv2.

\begin{table*}[t]
  \centering
  \caption{Controlled comparison of trajectory backpropagation in cross-space distillation. All methods share the active-state selection rule and use $N/K/M=20/4/2$ and PDMD. LeapAlign uses a four-point extension. Evaluation follows the cross-space protocol in Sec.~\ref{sec:supp_image_distillation}. GPU-h includes fake updates. Aesth., IR, and Pick denote Aesthetic, ImageReward, and PickScore. Bold marks the best score at each student update count.}
  \label{tab:cross_space_backprop_full}
  \begingroup
  \fontsize{9}{10.5}\selectfont
  \setlength{\tabcolsep}{2.2pt}
  \renewcommand{\arraystretch}{1.08}
  \begin{tabular*}{\linewidth}{@{\extracolsep{\fill}}lrr*{6}{r}@{}}
    \toprule
    & & & \multicolumn{3}{c}{DrawBench} & \multicolumn{3}{c}{HPDv2} \\
    \cmidrule(lr){4-6}\cmidrule(l){7-9}
    Method & Updates & GPU-h & Aesth. & IR & Pick & HPS & Pick & IR \\
    \midrule
    AJB & 300 & 11.20 & \textbf{5.6433} & \textbf{0.9779} & \textbf{22.6948} & \textbf{0.3028} & \textbf{22.7823} & \textbf{1.1378} \\
    Sparse & 300 & 11.14 & 5.4306 & 0.7317 & 22.1386 & 0.2763 & 22.1580 & 0.9285 \\
    LeapAlign & 300 & 11.26 & 5.5533 & 0.9196 & 22.6325 & 0.3011 & 22.6221 & 1.0696 \\
    \addlinespace[3pt]
    AJB & 600 & 22.38 & \textbf{5.6933} & \textbf{1.0106} & \textbf{22.9042} & \textbf{0.3086} & \textbf{22.9437} & \textbf{1.1876} \\
    Sparse & 600 & 22.45 & 5.4933 & 0.8962 & 22.4005 & 0.2908 & 22.3588 & 1.0407 \\
    LeapAlign & 600 & 22.40 & 5.6553 & 0.9558 & 22.6647 & 0.2995 & 22.6299 & 1.1023 \\
    \addlinespace[3pt]
    AJB & 900 & 33.48 & \textbf{5.6518} & 0.9417 & \textbf{22.7401} & \textbf{0.3039} & \textbf{22.8075} & \textbf{1.1581} \\
    Sparse & 900 & 33.78 & 5.6084 & 0.9010 & 22.4713 & 0.2962 & 22.4731 & 1.0630 \\
    LeapAlign & 900 & 33.57 & 5.6113 & \textbf{0.9773} & 22.6501 & 0.2991 & 22.6140 & 1.0691 \\
    \addlinespace[3pt]
    AJB & 1,200 & 44.49 & \textbf{5.7026} & \textbf{1.0063} & \textbf{22.8747} & \textbf{0.3105} & \textbf{22.8312} & \textbf{1.1730} \\
    Sparse & 1,200 & 45.13 & 5.5873 & 0.9244 & 22.5352 & 0.3025 & 22.5789 & 1.1243 \\
    LeapAlign & 1,200 & 44.87 & 5.5857 & 0.8249 & 22.4547 & 0.2953 & 22.4595 & 1.0610 \\
    \addlinespace[3pt]
    AJB & 1,500 & 55.60 & \textbf{5.6629} & 0.9492 & \textbf{22.8393} & \textbf{0.3082} & \textbf{22.7913} & 1.1267 \\
    Sparse & 1,500 & 56.72 & 5.6053 & \textbf{0.9695} & 22.6408 & 0.3064 & 22.6883 & \textbf{1.1533} \\
    LeapAlign & 1,500 & 56.18 & 5.5732 & 0.8917 & 22.4942 & 0.2918 & 22.4261 & 1.0799 \\
    \addlinespace[3pt]
    AJB & 1,800 & 66.73 & \textbf{5.7636} & \textbf{0.9917} & \textbf{22.8908} & \textbf{0.3148} & \textbf{22.9838} & \textbf{1.1824} \\
    Sparse & 1,800 & 68.31 & 5.5616 & 0.8348 & 22.4524 & 0.2923 & 22.4871 & 1.0826 \\
    LeapAlign & 1,800 & 67.64 & 5.5344 & 0.8393 & 22.3900 & 0.2924 & 22.4427 & 1.0501 \\
    \bottomrule
  \end{tabular*}
  \endgroup
\end{table*}

\begin{table*}[t]
  \centering
  \caption{Cross-space training checkpoints for the DMD-based single-jump configuration ($N/K/M=20/1/1$) and HOPD ($20/4/2$). The single-jump configuration uses independent uniform feedback times, while HOPD queries selected rollout times. Evaluation follows the cross-space protocol in Sec.~\ref{sec:supp_image_distillation}. Bold marks the higher score within each checkpoint pair.}
  \label{tab:cross_space_single_jump}
  \begingroup
  \fontsize{9}{10.5}\selectfont
  \setlength{\tabcolsep}{2.2pt}
  \renewcommand{\arraystretch}{1.08}
  \begin{tabular*}{\linewidth}{@{\extracolsep{\fill}}lr*{6}{r}@{}}
    \toprule
    & & \multicolumn{3}{c}{DrawBench} & \multicolumn{3}{c}{HPDv2} \\
    \cmidrule(lr){3-5}\cmidrule(l){6-8}
    Method & Updates & Aesth. & IR & Pick & HPSv2.1 & Pick & IR \\
    \midrule
    DMD & 300 & \textbf{5.8108} & 0.8929 & 22.5130 & \textbf{0.30303} & 22.5571 & 1.1314 \\
    HOPD & 300 & 5.6433 & \textbf{0.9779} & \textbf{22.6948} & 0.30281 & \textbf{22.7823} & \textbf{1.1378} \\
    \addlinespace[3pt]
    DMD & 600 & \textbf{5.8743} & 0.8875 & 22.4360 & \textbf{0.30865} & 22.4532 & \textbf{1.2073} \\
    HOPD & 600 & 5.6933 & \textbf{1.0106} & \textbf{22.9042} & 0.30858 & \textbf{22.9437} & 1.1876 \\
    \addlinespace[3pt]
    DMD & 900 & \textbf{5.8925} & 0.9091 & 22.2861 & \textbf{0.30858} & 22.3656 & \textbf{1.1906} \\
    HOPD & 900 & 5.6518 & \textbf{0.9417} & \textbf{22.7401} & 0.30387 & \textbf{22.8075} & 1.1581 \\
    \addlinespace[3pt]
    DMD & 1,200 & \textbf{5.8919} & 0.5657 & 21.6761 & 0.27986 & 21.3798 & 0.8347 \\
    HOPD & 1,200 & 5.7026 & \textbf{1.0063} & \textbf{22.8747} & \textbf{0.31046} & \textbf{22.8312} & \textbf{1.1730} \\
    \addlinespace[3pt]
    DMD & 1,500 & \textbf{5.8551} & 0.3611 & 21.4552 & 0.28858 & 21.3305 & 0.8127 \\
    HOPD & 1,500 & 5.6629 & \textbf{0.9492} & \textbf{22.8393} & \textbf{0.30818} & \textbf{22.7913} & \textbf{1.1267} \\
    \addlinespace[3pt]
    DMD & 1,800 & 5.5100 & -0.8942 & 20.2949 & 0.19120 & 19.2174 & -1.1481 \\
    HOPD & 1,800 & \textbf{5.7636} & \textbf{0.9917} & \textbf{22.8908} & \textbf{0.31479} & \textbf{22.9838} & \textbf{1.1824} \\
    \bottomrule
  \end{tabular*}
  \endgroup
\end{table*}

\begin{table*}[t]
  \centering
  \caption{Feedback endpoint ablation with $N/K/M=20/4/2$ and interval-weighted gradients. Reconstruction uses feedback at $\widetilde y_0$, and Rollout uses feedback at $y_0$ through Eq.~\eqref{eq:endpoint_connector}. Evaluation follows the cross-space protocol in Sec.~\ref{sec:supp_image_distillation}. Bold marks the higher score in each checkpoint pair.}
  \label{tab:feedback_endpoint_full}
  \begingroup
  \fontsize{9}{10.5}\selectfont
  \setlength{\tabcolsep}{2.2pt}
  \renewcommand{\arraystretch}{1.08}
  \begin{tabular*}{\linewidth}{@{\extracolsep{\fill}}lr*{6}{r}@{}}
    \toprule
    & & \multicolumn{3}{c}{DrawBench} & \multicolumn{3}{c}{HPDv2} \\
    \cmidrule(lr){3-5}\cmidrule(l){6-8}
    Feedback endpoint & Updates & Aesth. & IR & Pick & HPSv2.1 & Pick & IR \\
    \midrule
    Reconstruction & 300 & \textbf{5.6433} & \textbf{0.9779} & \textbf{22.6948} & \textbf{0.30281} & \textbf{22.7823} & \textbf{1.1378} \\
    Rollout & 300 & 5.4990 & 0.8507 & 22.5458 & 0.29734 & 22.6087 & 1.0872 \\
    \addlinespace[3pt]
    Reconstruction & 600 & \textbf{5.6933} & \textbf{1.0106} & \textbf{22.9042} & \textbf{0.30858} & \textbf{22.9437} & \textbf{1.1876} \\
    Rollout & 600 & 5.4767 & 0.8971 & 22.5561 & 0.29586 & 22.4779 & 1.1050 \\
    \addlinespace[3pt]
    Reconstruction & 900 & \textbf{5.6518} & \textbf{0.9417} & \textbf{22.7401} & \textbf{0.30387} & \textbf{22.8075} & \textbf{1.1581} \\
    Rollout & 900 & 5.5192 & 0.8474 & 22.3851 & 0.28826 & 22.4419 & 1.0564 \\
    \addlinespace[3pt]
    Reconstruction & 1,200 & \textbf{5.7026} & \textbf{1.0063} & \textbf{22.8747} & \textbf{0.31046} & \textbf{22.8312} & \textbf{1.1730} \\
    Rollout & 1,200 & 5.5595 & 0.8492 & 22.4853 & 0.29540 & 22.6157 & 1.1228 \\
    \bottomrule
  \end{tabular*}
  \endgroup
\end{table*}

\paragraph{Controlled backpropagation comparison.}
Figure~\ref{fig:cross_space_backprop} and Table~\ref{tab:cross_space_backprop_full} compare the trajectory-backpropagation mechanisms of AJB, FlowBP-Sparse~\cite{wang2026exploring} (Sparse), and LeapAlign~\cite{liang2026leapalign} within the same cross-space distribution-matching setup.
All three use $N/K/M=20/4/2$ and the active-state selection rule in Sec.~\ref{sec:method_cached}.
This shared selection rule and backward budget focus the comparison on trajectory reconstruction and gradient propagation.
All three use PDMD and share the same models, training prompts, and optimizer settings.
LeapAlign uses a four-point extension of its discounted straight-through connections, with $\alpha=0.1$.

Sparse and AJB both use detached local gradients without cross-step state Jacobians.
Sparse evaluates feedback at the full rollout endpoint and weights active derivatives by their local Euler steps.
AJB evaluates feedback at its interval reconstruction and uses the same interval weights for reconstruction and backpropagation.
FlowBP-Bridge and FlowBP-Lagrange also evaluate feedback at the full rollout endpoint.
They retain gradient coupling through a trajectory split, with Lagrange additionally using higher-order quadrature.

\paragraph{Single-jump comparison.}
Table~\ref{tab:cross_space_single_jump} compares single-jump DMD with HOPD across training checkpoints using their respective configurations.

\paragraph{Feedback endpoint.}
\label{sec:supp_exp_feedback_end}
Table~\ref{tab:feedback_endpoint_full} compares feedback at the AJB reconstruction $\widetilde y_0$ with feedback at the full rollout endpoint $y_0$.
The rollout-endpoint variant sends
\begin{equation}
    y_0^{\mathrm{conn}}
    =\operatorname{sg}(y_0)
    +\bigl[\widetilde y_0-\operatorname{sg}(\widetilde y_0)\bigr]
    \label{eq:endpoint_connector}
\end{equation}
through the bridge.
Its forward value is $y_0$, and its student derivative follows the AJB reconstruction.
We use $N/K/M=20/4/2$ and keep the selected-time query rule, interval weights, and backward rule fixed for both variants.
Reconstruction feedback improves all six metrics at all four checkpoints, showing that the feedback-endpoint choice contributes to performance even when the weighting is unchanged.

\begin{table*}[t]
  \centering
  \caption{Backward interval weights with $N/K/M=20/4/2$. AJB uses interval weights $\Delta_j$, while Local uses Euler step sizes $h_j$. Both retain AJB's feedback endpoint and share optimizer settings without additional gradient rescaling. Evaluation follows the cross-space protocol in Sec.~\ref{sec:supp_image_distillation}. Bold marks the higher score in each checkpoint pair.}
  \label{tab:backward_interval_weights}
  \begingroup
  \fontsize{9}{10.5}\selectfont
  \setlength{\tabcolsep}{2.2pt}
  \renewcommand{\arraystretch}{1.08}
  \begin{tabular*}{\linewidth}{@{\extracolsep{\fill}}lr*{6}{r}@{}}
    \toprule
    & & \multicolumn{3}{c}{DrawBench} & \multicolumn{3}{c}{HPDv2} \\
    \cmidrule(lr){3-5}\cmidrule(l){6-8}
    Backward weights & Updates & Aesth. & IR & Pick & HPSv2.1 & Pick & IR \\
    \midrule
    AJB $\Delta_j$ & 600 & \textbf{5.6933} & \textbf{1.0106} & \textbf{22.9042} & \textbf{0.30858} & \textbf{22.9437} & \textbf{1.1876} \\
    Local $h_j$ & 600 & 5.6107 & 0.6545 & 22.1485 & 0.28167 & 22.2324 & 0.9922 \\
    \addlinespace[3pt]
    AJB $\Delta_j$ & 1,200 & 5.7026 & \textbf{1.0063} & \textbf{22.8747} & \textbf{0.31046} & \textbf{22.8312} & \textbf{1.1730} \\
    Local $h_j$ & 1,200 & \textbf{5.7035} & 0.9428 & 22.6372 & 0.29796 & 22.5016 & 1.0966 \\
    \addlinespace[3pt]
    AJB $\Delta_j$ & 1,800 & \textbf{5.7636} & \textbf{0.9917} & \textbf{22.8908} & \textbf{0.31479} & \textbf{22.9838} & \textbf{1.1824} \\
    Local $h_j$ & 1,800 & 5.6126 & 0.8946 & 22.6260 & 0.29464 & 22.6301 & 1.1030 \\
    \bottomrule
  \end{tabular*}
  \endgroup
\end{table*}

\paragraph{Backward interval weights.}
\label{sec:supp_backward_interval_weights}
In AJB, we use each selected velocity to represent a trajectory interval.
Differentiating the reconstructed endpoint weights its local gradient by the duration of that interval, $\Delta_j$, rather than the size of a single Euler step.
With AdamW, a larger sum of these weights does not imply a proportionally larger parameter update.
Table~\ref{tab:backward_interval_weights} compares this design with using the original Euler step sizes $h_j$ in the backward pass, while keeping the reconstruction and feedback endpoint unchanged.
AJB's interval weighting yields higher scores in 17 of the 18 comparisons across three checkpoints, with consistent gains in HPSv2.1, PickScore, and ImageReward.
Together, these ablations support evaluating feedback at the AJB reconstruction and using its interval weights for backpropagation.

\begin{figure*}[t]
  \centering
  \includegraphics[width=\textwidth]{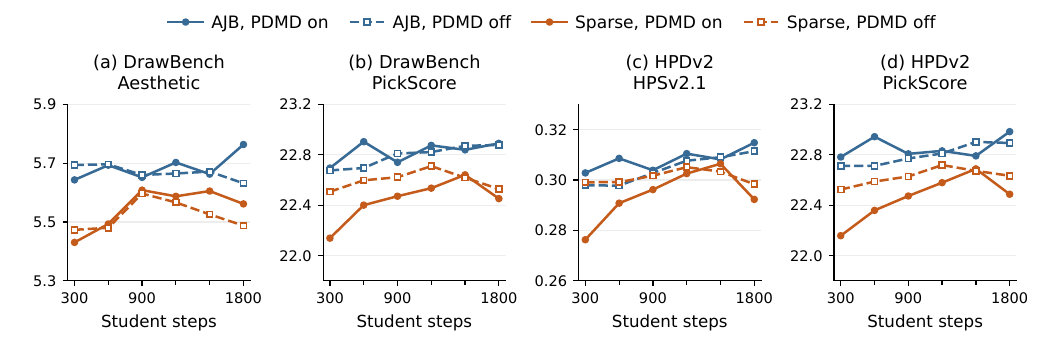}
  \caption{PDMD ablation for AJB and our FlowBP-Sparse adaptation in cross-space distillation with $N/K/M=20/4/2$. Solid and dashed lines denote PDMD on and off, respectively. Both PickScore panels share the same vertical scale. Higher scores are better.}
  \label{fig:pdmd_ablation}
\end{figure*}

\paragraph{Optional PDMD feedback stabilization.}
\label{sec:supp_pdmd}
We optionally apply PDMD~\cite{wang2026pdmd} to stabilize DMD feedback, independently of AJB.
PDMD projects the feedback direction, while AJB uses the same endpoint reconstruction and local gradient rule with either feedback choice.

Figure~\ref{fig:pdmd_ablation} compares AJB and Sparse with PDMD on and off at $N/K/M=20/4/2$.
AJB's curves are close overall across the two feedback settings, indicating a modest effect of PDMD on performance.
With PDMD enabled for both methods, AJB achieves higher scores on all four plotted metrics at every checkpoint.
With PDMD disabled for both, AJB remains higher in Aesthetic and both PickScores throughout training, and overtakes Sparse in HPSv2.1 at the later checkpoints.
AJB without PDMD also exceeds Sparse with PDMD on all four metrics throughout the evaluated training window.

For four-step HOPD, disabling PDMD improves performance at the reported training budget.
We use PDMD-off for the few-step comparisons in Sec.~\ref{sec:supp_few_step}.
These results complement the endpoint and interval-weight ablations in Tables~\ref{tab:feedback_endpoint_full} and~\ref{tab:backward_interval_weights} and demonstrate AJB's effectiveness across feedback choices.

\begin{table*}[tp]
  \centering
  \caption{Multi-step training with Full-DMD and HOPD under the same-space settings in Sec.~\ref{sec:supp_image_distillation}. GPU-h includes fake updates. GenEval and OCR exact match (OCR-E) are percentages, and Pick is DrawBench PickScore.}
  \label{tab:backprop_ablation}
  \begingroup
  \fontsize{9}{10.5}\selectfont
  \setlength{\tabcolsep}{2pt}
  \begin{tabular*}{\linewidth}{@{\extracolsep{\fill}}lrrrr@{}}
    \toprule
    Method & GPU-h & GenEval & OCR-E & Pick \\
    \midrule
    Full-DMD & 101.12 & 92.31 & 31.93 & 23.403 \\
    HOPD & 81.54 & \textbf{95.57} & \textbf{71.12} & \textbf{23.909} \\
    \bottomrule
  \end{tabular*}
  \endgroup
\end{table*}

\paragraph{Additional comparison with AnyOPD.}
We implement AnyOPD in our codebase and evaluate it using 400 anchoring updates followed by 800 on-policy updates.
We match HOPD's models, LoRA setup, and AdamW learning rate of $10^{-4}$.
AnyOPD uses 20-step student and teacher schedules, refinement strength $r\in\{15,\ldots,20\}$, and frozen DINOv2-Base CLS cosine matching.
An extra teacher rollout supplies the targets, and global feature matching may overlook fine-grained spatial differences.
After 1,200 updates, AnyOPD scores 5.490 Aesthetic and 21.937 PickScore on DrawBench, and 0.2780 HPSv2.1 and 21.614 PickScore on HPDv2.
HOPD scores 5.687, 22.907, 0.3090, and 22.941 on the same metrics, respectively.
The anchoring checkpoint scores higher than the final AnyOPD checkpoint on all four metrics, while HOPD exceeds both.

\paragraph{Same-space comparisons.}
Same-space distillation combines composition, text-rendering, and aesthetic feedback from three SD3.5 experts into one SD3.5-Medium student.
The experts are the GenEval, OCR, and aesthetic teacher adapters from DiffusionOPD, and the corresponding training prompt sets are from Flow-OPD.
The three task losses have equal weights.
Table~\ref{tab:multi_teacher_transfer} compares DanceOPD, DiffusionOPD~\cite{li2026diffusionopd}, and HOPD.
Our baseline implementations share the student initialization, expert teachers, training prompts, LoRA parameterization, student optimizer settings, and 25-step sampling grid.
DanceOPD matches a teacher prediction at one selected trajectory state, while DiffusionOPD matches the first 24 local transitions.
HOPD and Full-DMD share the fake-model update settings in Table~\ref{tab:experiment_setup}.
Trained students use 25 Euler steps and CFG 4.5 for evaluation.
The GenEval, OCR, and aesthetic teacher references use CFG 1, 4.5, and 4.5, respectively.
The reported DanceOPD, DiffusionOPD, and HOPD checkpoints use 7,900, 1,600, and 1,700 student updates, respectively.
The Full-DMD comparison is reported in Table~\ref{tab:backprop_ablation}.
Full-DMD uses $N/K/M=25/25/6$ and 900 student updates, while HOPD uses $25/6/6$ and 1,700 updates.
These comparisons report quality and cumulative training cost under each method's training configuration.
GPU-hours measure training time across all devices, including rollout, teacher queries, and fake updates when applicable.

\paragraph{Feedback query times.}
The feedback-query comparison uses either selected rollout times or independent times drawn uniformly from $(0,1)$.
The strategies differ in their query-time distributions and their coupling to the selected rollout states.
OCR similarity is 95.82\% with rollout-time reuse and 84.25\% with independent queries.
The corresponding OCR exact match scores are 71.12\% and 36.05\%, and DrawBench PickScores are 23.9089 and 23.7903.
Evaluation follows the same-space protocol above.
Ignoring case and spaces, OCR similarity uses normalized edit similarity with full credit when the recognized text contains the target, whereas exact match requires equality~\cite{li2026diffusionopd}.

\subsection{RL}
\label{sec:supp_reward_optimization}

\begin{figure*}[tp]
    \centering
    \includegraphics[width=0.8\textwidth]{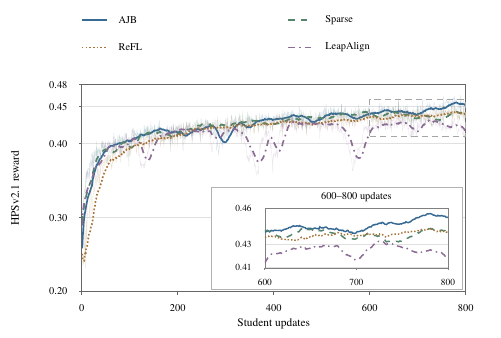}
    \caption{Training reward under RL with an HPSv2.1 objective.
    The AJB curve uses the smaller configuration in Table~\ref{tab:additional_objectives}(a).
    Thin traces show logged rewards and thick traces show trailing means over at most 21 student updates.
    The inset enlarges the same trailing means at updates 600--800.}
    \label{fig:reward_training}
\end{figure*}

We adapt ReFL, LeapAlign~\cite{liang2026leapalign}, and FlowBP-Sparse~\cite{wang2026exploring} to the same student, training prompts, and reward objective, denoting FlowBP-Sparse as Sparse.

We optimize all parameters of SD3.5-Medium using an HPSv2.1 hinge objective targeting 0.55.
We use 50,000 training prompts and 400 test prompts from HPDv2, with no overlap between the two sets.
All methods receive 800 student updates with the optimizer settings in Table~\ref{tab:experiment_setup}.
On the shared 25-step sampling grid, ReFL, LeapAlign, and Sparse use one, two, and four backward steps, respectively, while AJB uses four or eight. HPS, PickScore, and ImageReward use HPDv2.
Figure~\ref{fig:reward_training} compares ReFL, LeapAlign, Sparse, and the smaller AJB configuration in Table~\ref{tab:additional_objectives}(a).

\subsection{Few-step Distillation}
\label{sec:supp_few_step}

We adapt the DMD baselines to the same SD3.5-Medium student initialization, teacher, training prompts, and four-step Euler grid at $512{\times}512$.
Full-DMD differentiates through the complete four-step trajectory.
Our DMD baseline follows DMD2-style student sampling and differentiates through a single clean-sample prediction at a sampled trajectory state.
HOPD uses AJB with $N/K/M=4/2/2$, while Full-DMD and DMD each use one feedback query.
For this setting, score-query times are sampled independently of the rollout times used for student backpropagation.

All three methods train the full student and share the optimizer and fake-model update settings in Table~\ref{tab:experiment_setup}.
The main comparison uses 400 student updates.
Their inference budget is four model evaluations. NFE counts conditional and unconditional model evaluations separately.

\subsection{Application Discussion}

HOPD provides a way to transfer generative capabilities while retaining the student's architecture and multi-step sampler. 
Beyond the settings evaluated in this work, HOPD has potential applications in embodied intelligence, controllable generation and synthetic data creation, and diffusion language modeling.
For embodied intelligence, transferring generative capabilities to compact world models and diffusion policies could support efficient visual planning and robotic control~\cite{chi2025diffusion,wang2026world,team2026hy,zhou2026tau_0,wang2026oflow,qiu2026vid2wam}.
For controllable generation and synthetic data creation, specialized students could inherit capabilities for generating robot demonstrations, multi-view imagery, and geographic scenes, provided that the required control conditions are preserved~\cite{zhang2023adding,pan2025earthsynth,chen2026craft,huang2026ffp,he2026pp}.
Diffusion language models provide a further opportunity to explore capability transfer while preserving iterative text generation~\cite{nie2026large,he2023diffusionbert}.
These directions extend the scope of capability transfer beyond the visual generation tasks studied here.

\section{Trajectory Backpropagation Formulations}
\label{sec:supp_backprop_constructions}

\begin{figure*}[tp]
    \centering
    \includegraphics[width=0.75\textwidth]{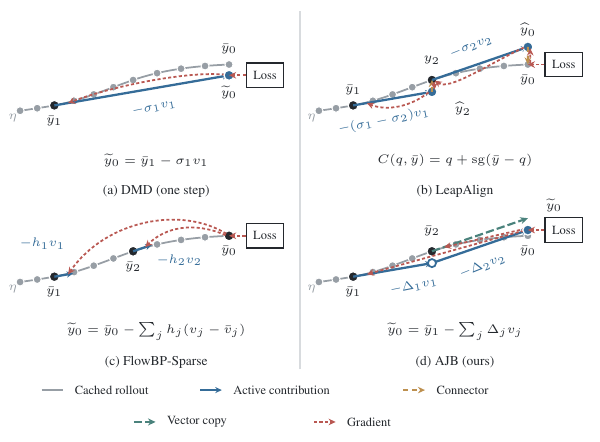}
    \caption{
        Endpoint construction and gradient flow on a shared cached rollout.
        Gray paths are detached. The schematic shows endpoint values and gradient paths, omitting discount factors.
        Here $v_j$ and $\bar v_j$ denote replayed and detached cached velocities.
        Local Euler step sizes are $h_j$, and intervals between selected states are $\Delta_j$.
        The open vertex in AJB is a partial sum, with each velocity evaluated at its own cached input.
    }
    \label{fig:method_comparison}
\end{figure*}

Figure~\ref{fig:method_comparison} compares four constructions on a shared cached rollout.
We use the notation of Section~\ref{sec:method_cached}, with $\bar y_0=\operatorname{sg}(y_0)$.
For detached inputs, write $v_j=v_\theta(\bar y_j,c_S,\sigma_j)$ and let $\bar v_j$ denote the detached cached velocity.
The interval weights $\Delta_j$ follow Eq.~\eqref{eq:cached_endpoint}, whereas $h_j=\tau_{i_j}-\tau_{i_j+1}$ is the original Euler step size at the $j$th selected state.
We omit gradient discounting and optional overall gradient rescaling to show the underlying constructions.

\paragraph{DMD (one step).}
In the flow parameterization, a single-step DMD prediction~\cite{yin2024one} is
\begin{equation}
    \widetilde y_0=\bar y_1-\sigma_1v_1.
    \label{eq:supp_dmd_construction}
\end{equation}

\paragraph{LeapAlign.}
With the connector $C(q,\bar y)=q+\operatorname{sg}(\bar y-q)$, the two leaps~\cite{liang2026leapalign} give
\begin{equation}
    \begin{aligned}
        \widehat y_2 &= \bar y_1-(\sigma_1-\sigma_2)v_1,\\
        y_2 &= C(\widehat y_2,\bar y_2),\\
        \widehat y_0 &= y_2-\sigma_2v_\theta(y_2,c_S,\sigma_2),\\
        \widetilde y_0 &= C(\widehat y_0,\bar y_0).
    \end{aligned}
    \label{eq:supp_leap_construction}
\end{equation}
The second input $y_2$ has the cached value but retains the first leap's gradient.

\paragraph{FlowBP-Sparse.}
Sparse~\cite{wang2026exploring} preserves the rollout endpoint while differentiating selected local Euler updates:
\begin{equation}
    \widetilde y_0=\bar y_0-\sum_{j=1}^{K}h_j(v_j-\bar v_j).
    \label{eq:supp_sparse_construction}
\end{equation}

\paragraph{AJB.}
We sum displacements over the intervals between selected states:
\begin{equation}
    \widetilde y_0=\bar y_1-\sum_{j=1}^{K}\Delta_jv_j.
    \label{eq:supp_ajb_construction}
\end{equation}
AJB uses the interval weights both to reconstruct the endpoint and to weight the local gradient contributions.
We evaluate feedback on this shared reconstruction and backpropagate it independently through each selected prediction.
Each prediction takes its own cached state as input, while the open vertex only accumulates displacements.

\section{Distribution-Matching Feedback and AJB Approximation}
\label{sec:supp_dm_ajb}

\newtheorem{suppproposition}{Proposition}
\renewcommand{\thesuppproposition}{\arabic{suppproposition}}

\paragraph{Ideal feedback and the practical surrogate.}
Let $s_q$ and $s_T$ be the exact scores of $q_{\theta,t}^B$ and $p_{T,t}$ at $x_t$.
The gradient direction in the clean teacher space is $g_{\mathrm{KL}}=(1-t)(s_q-s_T)$.
Under standard differentiability and integrability assumptions, reparameterizing the KL gives~\cite{yin2024one}
\begin{equation}
    \nabla_\theta\mathcal L_{\mathrm{DM}}
    =
    \mathbb E_{c,\,\eta,\,t\sim\nu,\,\epsilon}\!\left[
        (J_\theta x_0)^\top g_{\mathrm{KL}}
    \right].
    \label{eq:ideal_dm_gradient}
\end{equation}
Here $J_\theta x_0$ is the Jacobian of the bridged sample with respect to student parameters.
The explicit density derivative has zero expectation because $q_{\theta,t}^B$ is normalized.
Let $v_T^*$ and $v_q^*$ denote the optimal velocities of the teacher and bridged student distributions.
For the path in Eq.~\eqref{eq:teacher_corruption}, $v^*=\mathbb E_{x_0,\epsilon}[\epsilon-x_0\mid x_t,c,t]$, with score $s=-(x_t+(1-t)v^*)/t$.
Here $x_0$ follows $p_{T,0}$ for $v_T^*$ and $q_\theta^B$ for $v_q^*$, conditioned on $c$.
Then
\begin{equation}
    g_{\mathrm{KL}}
    =
    \frac{(1-t)^2}{t}
    \left(v_T^*-v_q^*\right).
    \label{eq:ideal_velocity_direction}
\end{equation}
This identity motivates feedback based on teacher and student velocity estimates.

The practical direction in Eq.~\eqref{eq:practical_dm_direction} replaces exact scores with learned predictions and uses teacher guidance and reconstruction-based normalization in place of the analytic time weighting.
It therefore defines surrogate feedback rather than an unbiased estimate of Eq.~\eqref{eq:ideal_velocity_direction}.
With the sampled feedback held fixed by stop-gradient, Eq.~\eqref{eq:student_surrogate} implements the supplied direction exactly.

\paragraph{Proof of Theorem~\ref{thm:ajb_endpoint}.}
We first relate the backward budget $K$ to the accuracy of the reconstructed endpoint.
The theorem quantifies the error introduced when each selected velocity represents an interval of the full rollout.
Fix student parameters, conditioning, guidance, and a deterministic Euler rollout.
Write $h_n=\tau_n-\tau_{n+1}>0$ and $v_n=v_\theta(y_{\tau_n},c_S,\tau_n)$ for $0\leq n<N$.
The velocity variation satisfies $\|v_n-v_m\|\leq L|\tau_n-\tau_m|$ on this fixed rollout, with $L$ independent of the selected indices.

For any selection $i_1<\cdots<i_K$, set $i_{K+1}=N$.
The cached state at $i_1$ already contains the rollout prefix, so the full endpoint can be written as
\begin{equation}
    y_0=y_{\tau_{i_1}}-\sum_{n=i_1}^{N-1}h_nv_n.
    \label{eq:ajb_suffix_endpoint}
\end{equation}
Since $\Delta_j=\sum_{n=i_j}^{i_{j+1}-1}h_n$, subtracting this endpoint from Eq.~\eqref{eq:cached_endpoint} gives
\begin{equation}
    \widetilde y_0-y_0
    =\sum_{j=1}^{K}\sum_{n=i_j}^{i_{j+1}-1}
    h_n\left(v_n-v_{i_j}\right).
    \label{eq:ajb_endpoint_error}
\end{equation}
The triangle inequality and the assumed velocity variation imply
\begin{equation}
    \begin{aligned}
    \|\widetilde y_0-y_0\|
    &\leq\sum_{j=1}^{K}\sum_{n=i_j}^{i_{j+1}-1}
    h_n\|v_n-v_{i_j}\|\\
    &\leq L\sum_{j=1}^{K}\sum_{n=i_j}^{i_{j+1}-1}
    h_n(\tau_{i_j}-\tau_n).
    \end{aligned}
    \label{eq:ajb_endpoint_bound}
\end{equation}
Within each interval,
\begin{equation}
    \begin{aligned}
    \sum_{n=i_j}^{i_{j+1}-1}h_n(\tau_{i_j}-\tau_n)
    &=\sum_{i_j\leq r<n<i_{j+1}}h_rh_n\\
    &=\frac12\left(\Delta_j^2-
        \sum_{n=i_j}^{i_{j+1}-1}h_n^2\right).
    \end{aligned}
    \label{eq:ajb_interval_identity}
\end{equation}
Therefore, every selection satisfies the deterministic bound
\begin{equation}
    \|\widetilde y_0-y_0\|
    \leq\frac{L}{2}\left(
        \sum_{j=1}^{K}\Delta_j^2-
        \sum_{n=i_1}^{N-1}h_n^2
    \right).
    \label{eq:ajb_refinement_bound}
\end{equation}
Let $d_j=i_{j+1}-i_j$ and $h_{\max}=\max_{0\leq n<N}h_n$.
There are $d_j(d_j-1)/2$ products in the first line of Eq.~\eqref{eq:ajb_interval_identity}, each at most $h_{\max}^2$.
Hence
\begin{equation}
    \|\widetilde y_0-y_0\|
    \leq\frac{Lh_{\max}^2}{2}
    \sum_{j=1}^{K}d_j(d_j-1).
    \label{eq:ajb_gap_bound}
\end{equation}

We now average over the uniformly sampled $K$-element subset of $\{0,\ldots,N-1\}$.
Set $z_0=i_1$ and $z_j=d_j-1$ for $1\leq j\leq K$.
These nonnegative integers satisfy $\sum_{j=0}^{K}z_j=N-K$.
The mapping between subsets and such tuples is bijective, so the tuples are uniform over the $\binom{N}{K}$ weak compositions of $N-K$ into $K+1$ parts.
Their coordinates are exchangeable, giving $\mathbb E[z_j]=(N-K)/(K+1)$.
For completeness, their second factorial moment follows by summing over the value $r$ of one coordinate:
\begin{equation}
    \begin{aligned}
    \mathbb E[z_j(z_j-1)]
    &=\frac{\sum_{r=0}^{N-K}r(r-1)\binom{N-r-1}{K-1}}
            {\binom{N}{K}}\\
    &=\frac{2\binom{N}{K+2}}{\binom{N}{K}}\\
    &=\frac{2(N-K)(N-K-1)}{(K+1)(K+2)}.
    \end{aligned}
    \label{eq:ajb_gap_moment}
\end{equation}
To obtain the second line, the numerator is the coefficient of $x^{N-K}$ in
$2x^2(1-x)^{-3}(1-x)^{-K}$.
We use $\binom{N}{q}=0$ for $q>N$, which also covers $N-K\in\{0,1\}$.
Since $d_j(d_j-1)=z_j(z_j-1)+2z_j$,
\begin{equation}
    \mathbb E[d_j(d_j-1)]
    =\frac{2(N-K)(N+1)}{(K+1)(K+2)}.
    \label{eq:ajb_gap_second_moment}
\end{equation}
Taking expectations in Eq.~\eqref{eq:ajb_gap_bound} yields the sharper bound
\begin{equation}
    \begin{aligned}
    \mathbb E_{\mathcal I}\!\left[\|\widetilde y_0-y_0\|\right]
    &\leq Lh_{\max}^2
        \frac{K(N+1)(N-K)}{(K+1)(K+2)}\\
    &\leq\frac{L(Nh_{\max})^2}{K+1}.
    \end{aligned}
    \label{eq:ajb_expected_sharp_bound}
\end{equation}
The last inequality follows from $K/(K+2)\leq1$ and $(N+1)(N-K)\leq N^2$ for $1\leq K\leq N$, proving Theorem~\ref{thm:ajb_endpoint}.
At $K=N$, every $d_j=1$ and both the reconstruction error and the sharper bound vanish.

\paragraph{Mean-squared reconstruction error.}
We next extend Theorem~\ref{thm:ajb_endpoint} to the mean-squared error.
This is the quantity needed to bound the KL discrepancy after the codec bridge and Gaussian corruption in Proposition~\ref{prop:supp_dm_approximation}.
Using the same weak composition $(z_0,\ldots,z_K)$, let $n=N-K$.
For nonnegative integers $a_0,\ldots,a_K$ with $a=\sum_j a_j$,
\begin{equation}
    \mathbb E\!\left[\prod_{j=0}^{K}(z_j)_{\underline{a_j}}\right]
    =\frac{(n)_{\underline a}\prod_{j=0}^{K}a_j!}
           {(K+1)^{\overline a}},
    \label{eq:ajb_joint_gap_moments}
\end{equation}
where $(u)_{\underline r}=u(u-1)\cdots(u-r+1)$ and
$(u)^{\overline r}=u(u+1)\cdots(u+r-1)$, with both equal to $1$ at $r=0$.
To obtain this identity, use
$\sum_{z\geq0}(z)_{\underline r}x^z=r!x^r(1-x)^{-r-1}$.
The sum over compositions is the coefficient of $x^n$ in
$(\prod_j a_j!)x^a(1-x)^{-(K+1+a)}$.
Dividing by the number of compositions, $\binom{n+K}{K}$, gives Eq.~\eqref{eq:ajb_joint_gap_moments}, including zero when $a>n$.

Let $S=\sum_{j=1}^{K}z_j(z_j+1)=\sum_{j=1}^{K}d_j(d_j-1)$ and
$f_r=(n)_{\underline r}/(K+1)^{\overline r}$.
Writing $b_j=z_j(z_j+1)$, Eq.~\eqref{eq:ajb_joint_gap_moments} gives
\begin{equation}
    \begin{aligned}
    \mathbb E[b_j^2]&=24f_4+48f_3+28f_2+4f_1,\\
    \mathbb E[b_i b_j]&=4f_4+8f_3+4f_2\quad(i\ne j).
    \end{aligned}
    \label{eq:ajb_squared_gap_terms}
\end{equation}
Set $D_K=(N-K)(N+1)$.
Summing the diagonal and cross terms yields
\begin{equation}
    \begin{aligned}
    \mathbb E[S^2]
    &=4K\big[(K+5)(f_4+2f_3)+(K+6)f_2+f_1\big]\\
    &=\frac{4KD_K[(K+5)D_K+2]}
            {(K+1)(K+2)(K+3)(K+4)}.
    \end{aligned}
    \label{eq:ajb_squared_gap_moment}
\end{equation}
Squaring Eq.~\eqref{eq:ajb_gap_bound} therefore gives
\begin{equation}
    \begin{aligned}
    \mathbb E_{\mathcal I}\!\left[\|\widetilde y_0-y_0\|^2\right]
    &\leq\frac{L^2h_{\max}^4KD_K[(K+5)D_K+2]}
                  {(K+1)(K+2)(K+3)(K+4)}\\
    &\leq\frac{L^2(Nh_{\max})^4}{(K+1)^2}.
    \end{aligned}
    \label{eq:ajb_mean_squared_bound}
\end{equation}
For the last inequality, $D_K\leq N^2$ and $N\geq1$ bound the numerator without $L^2h_{\max}^4$ by $K(K+7)N^4$.
Then use $K(K+1)(K+7)\leq(K+2)(K+3)(K+4)$.
The sharper squared-error bound also vanishes at $K=N$.

\paragraph{From reconstruction to distribution matching.}
We train the fake model on full rollouts and evaluate student feedback at reconstructed endpoints.
We now connect these two distributions through the ideal distribution-matching objective.
For this analysis, we fix a condition $c$, an Euler grid $1\geq\tau_0>\cdots>\tau_N=0$, and the current parameters $\theta_\star$.
For each initial noise $\eta$, we generate and freeze the cached states in Eq.~\eqref{eq:cached_endpoint} at $\theta_\star$.
Replaying the selected velocities with parameters $\theta$ defines a local family of reconstructed endpoints $\widetilde y_0(\theta)$.
The cached states, selected indices, and interval weights remain fixed when differentiating this family.
The full reference endpoint is $y_0^\star=G_{\theta_\star}(\eta,c_S)$.
Conditioning on $c$ is suppressed below.

Let $t$ be a query time drawn uniformly from the $M$ queried times, and let $\nu$ denote its marginal distribution.
For every rollout index $n$, its query probability is
$(K/N)(M/K)(1/M)=1/N$.
Thus $\nu$ is uniform on $\{\tau_0,\ldots,\tau_{N-1}\}$, independently of $K$ and $M$, and averaging over the $M$ queries has the same expectation.
The selected set $\mathcal I$ and $t$ can be dependent, but both are sampled independently of $\eta$.
Define $\widetilde q_{K,\theta,t}^B$ as the conditional distribution, given this query time $t$, of
\begin{equation}
    \widetilde x_t=(1-t)B(\widetilde y_0(\theta))+t\epsilon,
    \qquad \epsilon\sim\mathcal N(0,I_T).
    \label{eq:supp_reconstruction_corruption}
\end{equation}
Here $\epsilon$ is independent of the rollout and query selection.
The corresponding full-endpoint distribution is
$q_{\star,t}^B=q_{\theta_\star,t}^B$.
In particular, $\widetilde q_{K,\theta,t}^B$ averages over $\mathcal I$ conditional on $t$, rather than assuming independent query and reconstruction sampling.

Let $L_\eta$ be the velocity-variation constant in Theorem~\ref{thm:ajb_endpoint} for the rollout generated from $\eta$, and assume $\bar L^2=\mathbb E_\eta[L_\eta^2]<\infty$.
Since $\mathcal I$ is independent of $\eta$, Eq.~\eqref{eq:ajb_mean_squared_bound} implies
\begin{equation}
    \begin{aligned}
    \delta_K^2
    &:=\mathbb E_{\eta,\mathcal I}
        \|\widetilde y_0(\theta_\star)-y_0^\star\|^2\\
    &\leq\frac{\bar L^2(Nh_{\max})^4}{(K+1)^2}.
    \end{aligned}
    \label{eq:supp_population_endpoint_error}
\end{equation}
We use Euclidean norms throughout these bounds.

In Proposition~\ref{prop:supp_dm_approximation}, $\mathcal J_K$ measures how well the reconstructed distribution matches the teacher.
The frozen full-rollout reference supplies its linearized objective $\mathcal F_K$.

\begin{suppproposition}[Objective approximation]
\label{prop:supp_dm_approximation}
Assume that $B$ is $L_B$-Lipschitz on the full and reconstructed endpoints at $\theta_\star$.
The reference KL $\mathbb E_{t\sim\nu}\mathrm{KL}(q_{\star,t}^B\|p_{T,t})$ is finite, as are the KL terms and log-density expectations below throughout the parameter domain considered.
Hold $q_{\star,t}^B$, the cache distribution, and the query rule fixed, and define
\begin{equation}
    \begin{aligned}
    \mathcal J_K(\theta)
    &=\mathbb E_{t\sim\nu}
        \mathrm{KL}(\widetilde q_{K,\theta,t}^B\|p_{T,t}),\\
    \mathcal F_K(\theta)
    &=\mathbb E_{t\sim\nu}\mathbb E_{x\sim\widetilde q_{K,\theta,t}^B}
        \log\frac{q_{\star,t}^B(x)}{p_{T,t}(x)}.
    \end{aligned}
    \label{eq:supp_local_dm_objectives}
\end{equation}
Then $\mathcal F_K$ is the first-order linearization of the KL objective in distribution space at $q_{\star,t}^B$, with exact remainder
\begin{equation}
    \begin{aligned}
    \mathcal H_K(\theta)
    &:=\mathcal J_K(\theta)-\mathcal F_K(\theta)\\
    &=\mathbb E_{t\sim\nu}
        \mathrm{KL}(\widetilde q_{K,\theta,t}^B\|q_{\star,t}^B)
        \geq0.
    \end{aligned}
    \label{eq:supp_dm_exact_remainder}
\end{equation}
Let $t_{\min}=\tau_{N-1}>0$ and $\kappa=(1-t_{\min})^2/t_{\min}^2$.
At the current parameters,
\begin{equation}
    0\leq\mathcal H_K(\theta_\star)
    \leq\frac{\kappa L_B^2}{2}\delta_K^2
    \leq\frac{\kappa L_B^2\bar L^2(Nh_{\max})^4}
                  {2(K+1)^2}.
    \label{eq:supp_dm_objective_bound}
\end{equation}
\end{suppproposition}

\noindent\textit{Proof.}
For any densities $q$, $r$, and $p$ with the stated finite expectations,
\begin{equation}
    \mathrm{KL}(r\|p)-\mathbb E_r\log(q/p)
    =\mathrm{KL}(r\|q).
    \label{eq:supp_kl_remainder_identity}
\end{equation}
The first variation of the KL functional at $q$ in the direction $r-q$ is
$\int(r-q)[1+\log(q/p)]$.
Since $\int(r-q)=0$, adding this variation to $\mathrm{KL}(q\|p)$ gives $\mathbb E_r\log(q/p)$.
Taking $q=q_{\star,t}^B$, $r=\widetilde q_{K,\theta,t}^B$, and $p=p_{T,t}$, then averaging over $t$, proves the linearization statement and Eq.~\eqref{eq:supp_dm_exact_remainder}.

To bound the remainder at $\theta_\star$, construct two joint laws of $(\eta,\mathcal I,t,x)$ with the same marginal law of $(\eta,\mathcal I,t)$.
Their conditional laws of $x$ are Gaussian with covariance $t^2I_T$ and respective means
$(1-t)B(\widetilde y_0(\theta_\star))$ and $(1-t)B(y_0^\star)$.
The conditional Gaussian KL is the squared distance between these means divided by $2t^2$.
Marginalizing $\eta$ and $\mathcal I$ cannot increase KL, so
\begin{equation}
    \begin{aligned}
    \mathcal H_K(\theta_\star)
    &\leq\mathbb E_{\eta,\mathcal I,t}\!\left[
       \frac{(1-t)^2}{2t^2}
       \|B(\widetilde y_0(\theta_\star))-B(y_0^\star)\|^2
       \right]\\
    &\leq\frac{\kappa L_B^2}{2}\delta_K^2.
    \end{aligned}
    \label{eq:supp_gaussian_coupling_bound}
\end{equation}
The common $t$ marginal makes the KL of the resulting $(t,x)$ laws equal to the expected conditional KL in Eq.~\eqref{eq:supp_dm_exact_remainder}.
Bounding the time factor before averaging preserves the dependence between $t$ and $\mathcal I$.
Equation~\eqref{eq:supp_population_endpoint_error} completes the proof.

Proposition~\ref{prop:supp_dm_approximation} connects reconstruction accuracy to supervision in the teacher space.
The KL divergence between the reconstructed and full query distributions is exactly the remainder of the ideal objective linearization, and its bound scales with the mean-squared endpoint error $\delta_K^2$.
We next impose local smoothness on this remainder to control the corresponding gradient error.

\paragraph{Assumptions and proof of Theorem~\ref{thm:ideal_feedback_gradient}.}
The gradients in the main-text statement are
$g_{\mathrm{rec}}=\nabla\mathcal J_K(\theta_\star)$ and
$g_{\mathrm{full}}=\nabla\mathcal F_K(\theta_\star)$,
with the local objectives defined in Eq.~\eqref{eq:supp_local_dm_objectives}.
Here $L_B$ is the bridge Lipschitz constant, $\bar L^2=\mathbb E_\eta[L_\eta^2]$, and $\kappa=(1-t_{\min})^2/t_{\min}^2$ for the fixed query grid.
Under the assumptions of Proposition~\ref{prop:supp_dm_approximation}, assume $\mathcal J_K$ and $\mathcal F_K$ are differentiable.
Suppose $\nabla\mathcal H_K$ is $\beta$-Lipschitz on a convex neighborhood within this domain containing both $\theta_\star$ and
$\theta_\star-\beta^{-1}\nabla\mathcal H_K(\theta_\star)$, where $\beta>0$ is uniform over the compared values of $K$.
Then
\begin{equation}
    \begin{aligned}
    &\|\nabla\mathcal J_K(\theta_\star)
          -\nabla\mathcal F_K(\theta_\star)\|\\
    &\qquad\leq\sqrt{\beta\kappa}\,L_B\delta_K\\
    &\qquad\leq
       \frac{\sqrt{\beta\kappa}\,L_B\bar L(Nh_{\max})^2}{K+1}.
    \end{aligned}
    \label{eq:supp_dm_gradient_bound}
\end{equation}

\noindent\textit{Proof.}
Let $g_H=\nabla\mathcal H_K(\theta_\star)$.
Integrating the gradient along the segment from $\theta_\star$ to $\theta_\star-g_H/\beta$, the Lipschitz assumption gives
\begin{equation}
    \begin{aligned}
    0
    &\leq\mathcal H_K(\theta_\star-g_H/\beta)\\
    &\leq\mathcal H_K(\theta_\star)
           -\frac{\|g_H\|^2}{2\beta}.
    \end{aligned}
    \label{eq:supp_nonnegative_smooth_bound}
\end{equation}
The first inequality follows from the nonnegative KL remainder.
Since $g_H=\nabla\mathcal J_K-\nabla\mathcal F_K$, Proposition~\ref{prop:supp_dm_approximation} gives Eq.~\eqref{eq:supp_dm_gradient_bound}.
The smoothness constant may depend on the model, parameter neighborhood, and fixed query grid.

Theorem~\ref{thm:ideal_feedback_gradient} bounds the ideal gradient bias from using the full-rollout score in place of the reconstructed-distribution score.
Both gradients are taken through the same cached reconstruction family.
Under the stated smoothness condition, their difference has an upper bound that decreases as $1/(K+1)$.

\paragraph{Feedback and local updates.}
We use the full-rollout distribution to define the reference feedback and the cached reconstruction to obtain local parameter gradients.
To see the feedback interpretation, let
$s_\star(x,t)=\nabla_x\log q_{\star,t}^B(x)$ and
$s_T(x,t)=\nabla_x\log p_{T,t}(x)$.
Writing $\widetilde x_0=B(\widetilde y_0(\theta))$, differentiation under the expectation gives
\begin{equation}
    \begin{aligned}
    \nabla_\theta\mathcal F_K
    =\mathbb E\!\big[&
        (J_\theta\widetilde x_0)^\top(1-t)\\
        &\cdot\big(s_\star(\widetilde x_t,t)
                 -s_T(\widetilde x_t,t)\big)\big].
    \end{aligned}
    \label{eq:supp_frozen_critic_gradient}
\end{equation}
We assume the required differentiability and integrability for this interchange.
This expression identifies $\nabla_\theta\mathcal F_K$ as ideal full-rollout feedback evaluated on the reconstructed samples.

In training, we apply the practical feedback described above through Eq.~\eqref{eq:student_surrogate}.
With its targets and cached states fixed, Eq.~\eqref{eq:cached_gradient} is the exact gradient of this local surrogate.
The interval-weighted local derivatives distribute shared endpoint feedback across the selected stages without multiplying cross-step state Jacobians.
At $K=N$, the reconstruction error and the ideal gradient discrepancy vanish at $\theta_\star$, while the parameter derivatives remain local.

Together, the reconstruction bound, Proposition~\ref{prop:supp_dm_approximation}, and Theorem~\ref{thm:ideal_feedback_gradient} connect the backward budget to endpoint accuracy, ideal objective approximation, and the accuracy of the ideal feedback gradient.
This analysis supports using a critic tied to the actual generated distribution together with a local reconstruction for multi-stage updates.
The ablations in Tables~\ref{tab:feedback_endpoint_full} and~\ref{tab:backward_interval_weights} assess the corresponding feedback-endpoint and interval-weight choices in training.

\clearpage
\section{Additional Qualitative Results}
\label{sec:supp_qualitative_results}

\subsection{Video Distillation}
\label{sec:supp_qualitative_video}

\begin{figure*}[p]
    \centering
    \includegraphics[width=\textwidth]{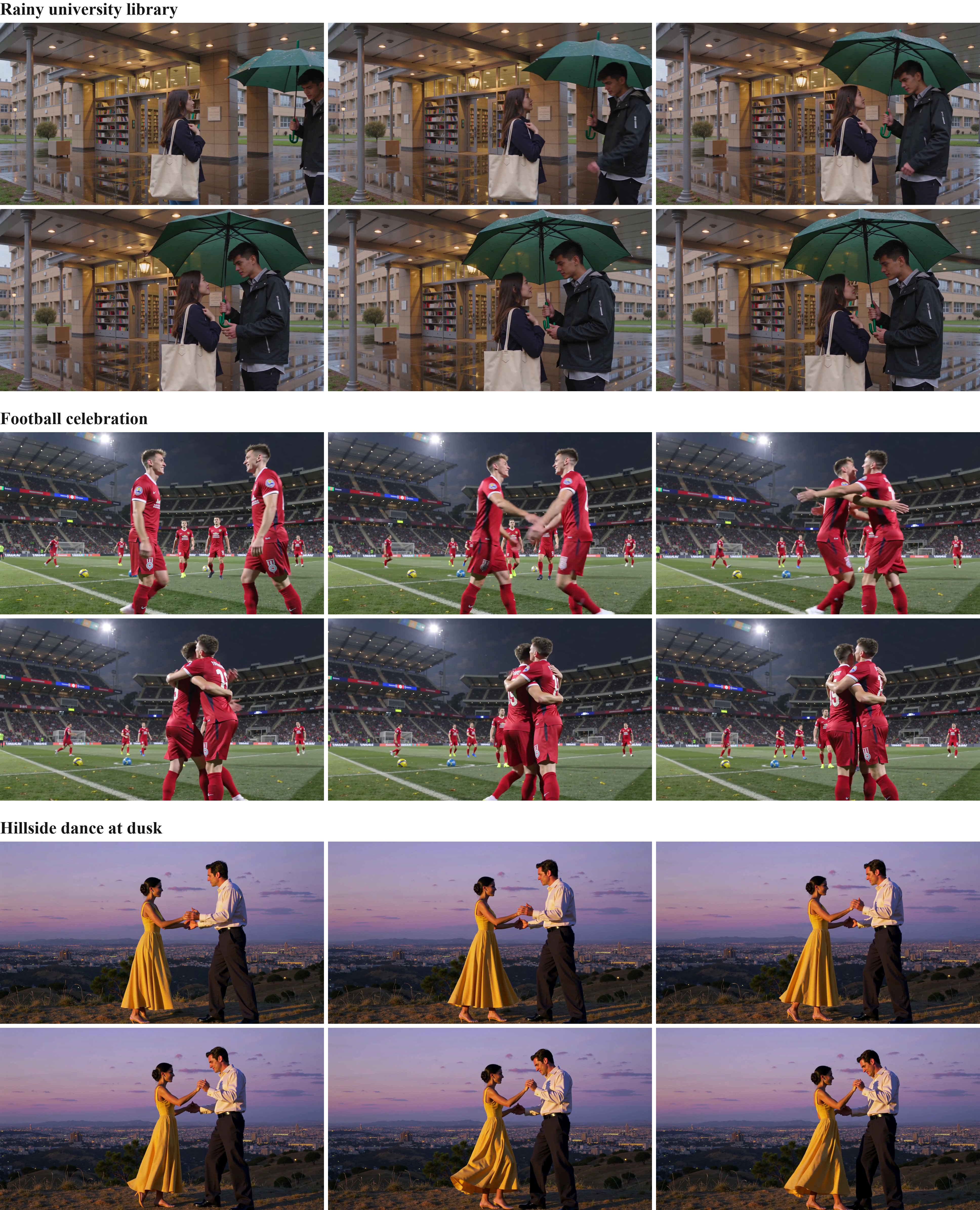}
    \caption{720p samples from \textbf{Wan2.1-T2V-1.3B} after HOPD distillation from \textbf{LTX-2.5}.}
    \label{fig:supp_video_additional_01}
\end{figure*}

\begin{figure*}[p]
    \centering
    \includegraphics[width=\textwidth]{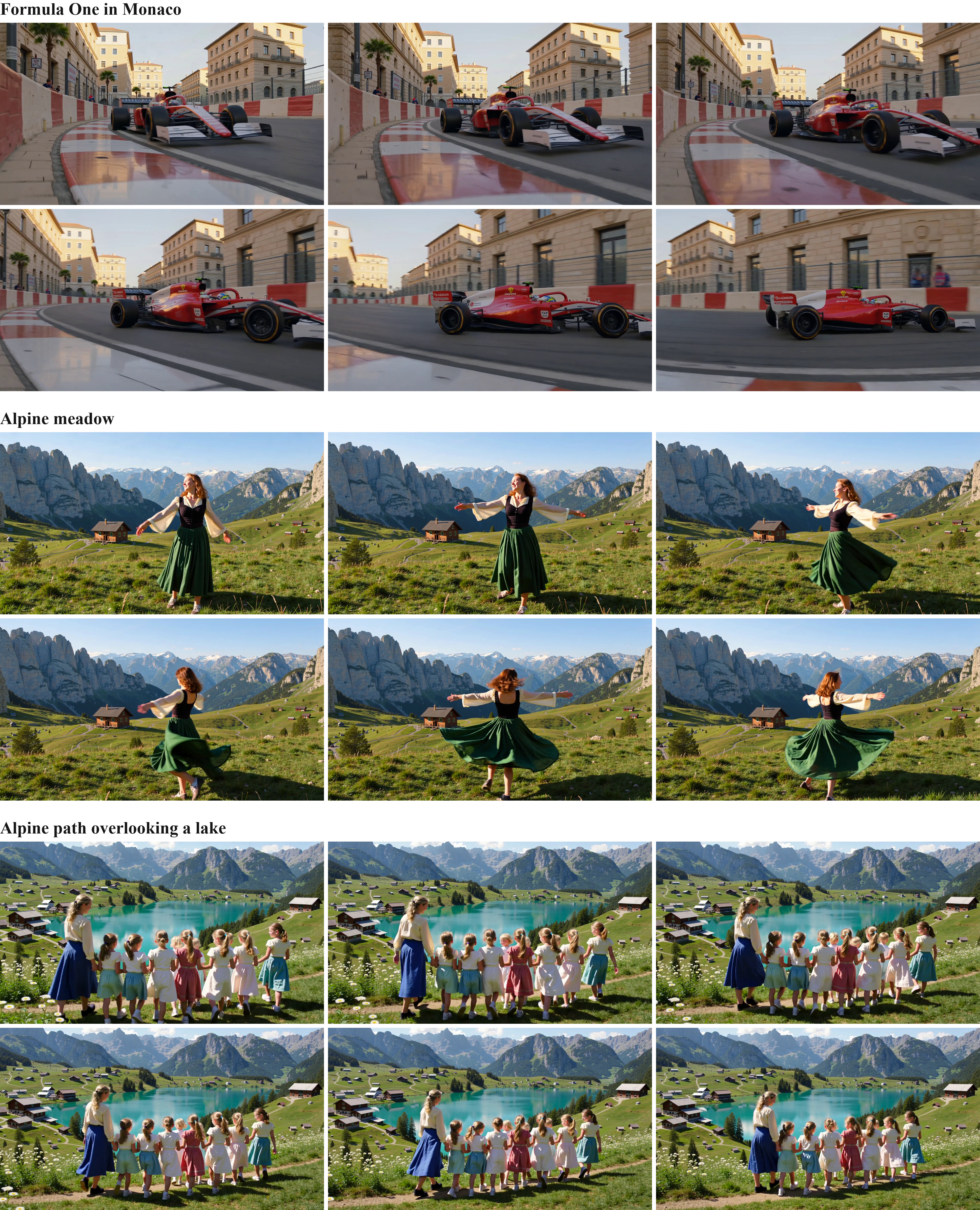}
    \caption{720p samples from \textbf{Wan2.1-T2V-1.3B} after HOPD distillation from \textbf{LTX-2.5} (continued).}
    \label{fig:supp_video_teaser_720p}
\end{figure*}

\begin{figure*}[p]
    \centering
    \includegraphics[width=\textwidth]{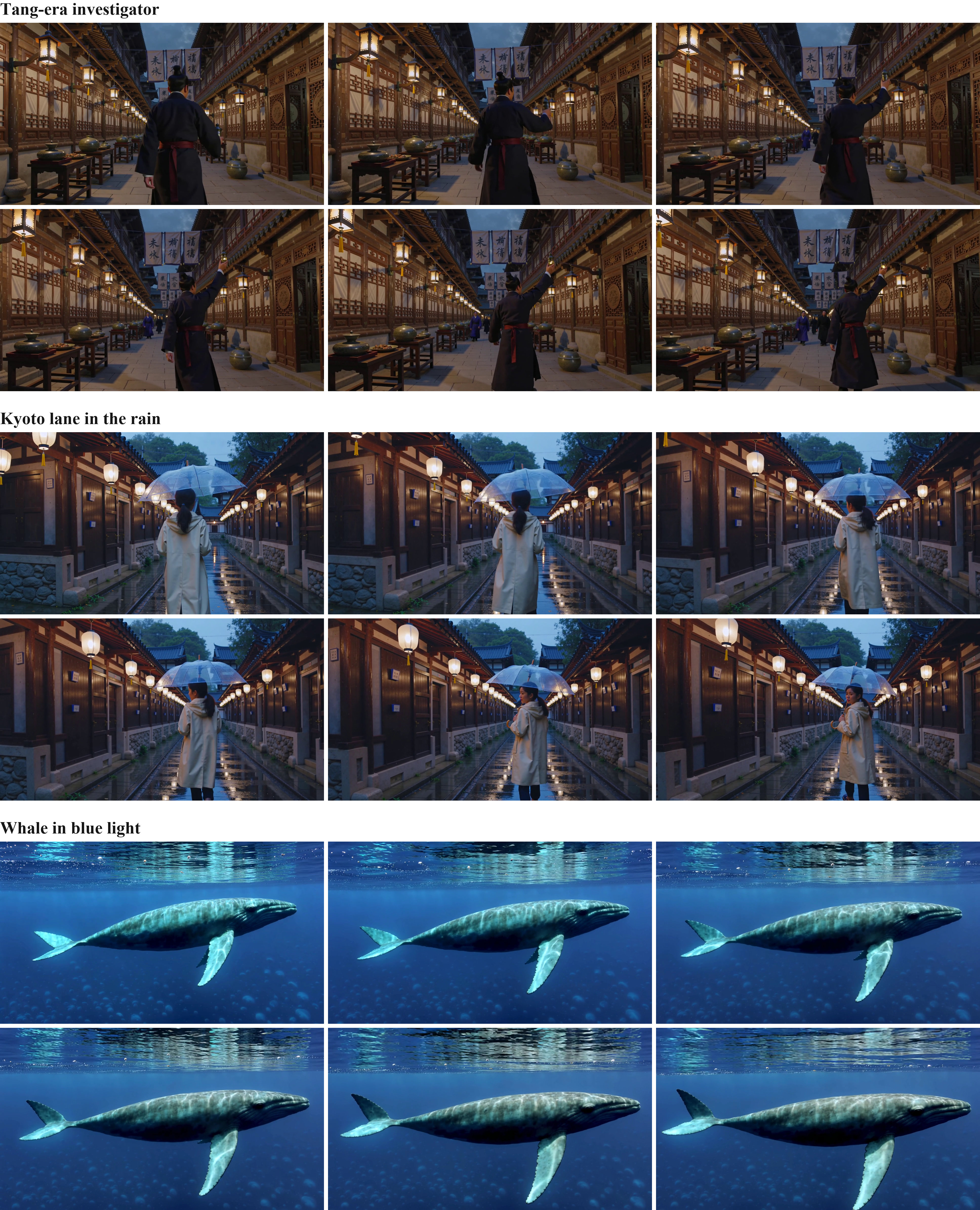}
    \caption{720p samples from \textbf{Wan2.1-T2V-1.3B} after HOPD distillation from \textbf{LTX-2.5} (continued).}
    \label{fig:supp_video_teaser_more}
\end{figure*}

Figures~\ref{fig:supp_video_additional_01}--\ref{fig:supp_video_teaser_more} show HOPD video samples for nine prompts, using Wan2.1-T2V-1.3B distilled from LTX-2.5.
The student is first trained for 800 student updates at $256{\times}448$, followed by 400 additional HOPD student updates at $512{\times}896$.
Both training stages use OpenVid prompts.
We use the resulting live weights after 1,200 cumulative student updates for native 720p generation.
All examples have a resolution of $720{\times}1280$ (height $\times$ width) and use 73 frames, and 60 Euler steps.
Each scene shows six frames in temporal order, read from left to right and then from top to bottom.

\begin{figure*}[p]
  \centering
  \includegraphics[width=\textwidth]{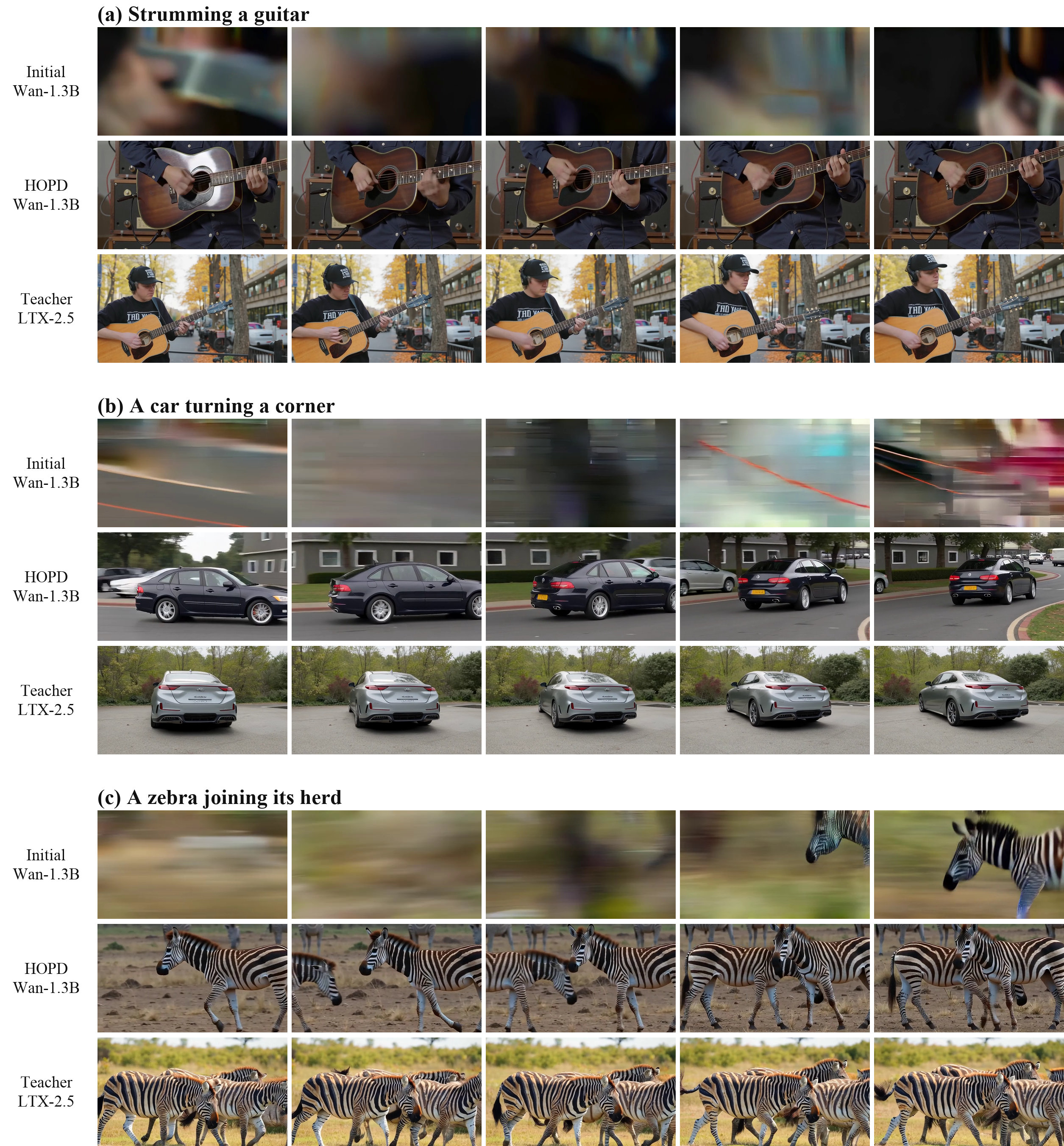}
  \caption{VBench comparisons of the initial student, HOPD student, and LTX-2.5 teacher: (a) strumming a guitar, (b) a car turning a corner, and (c) a zebra joining its herd.}
  \label{fig:supp_video_benchmark_motion}
\end{figure*}

\begin{figure*}[p]
  \centering
  \includegraphics[width=\textwidth]{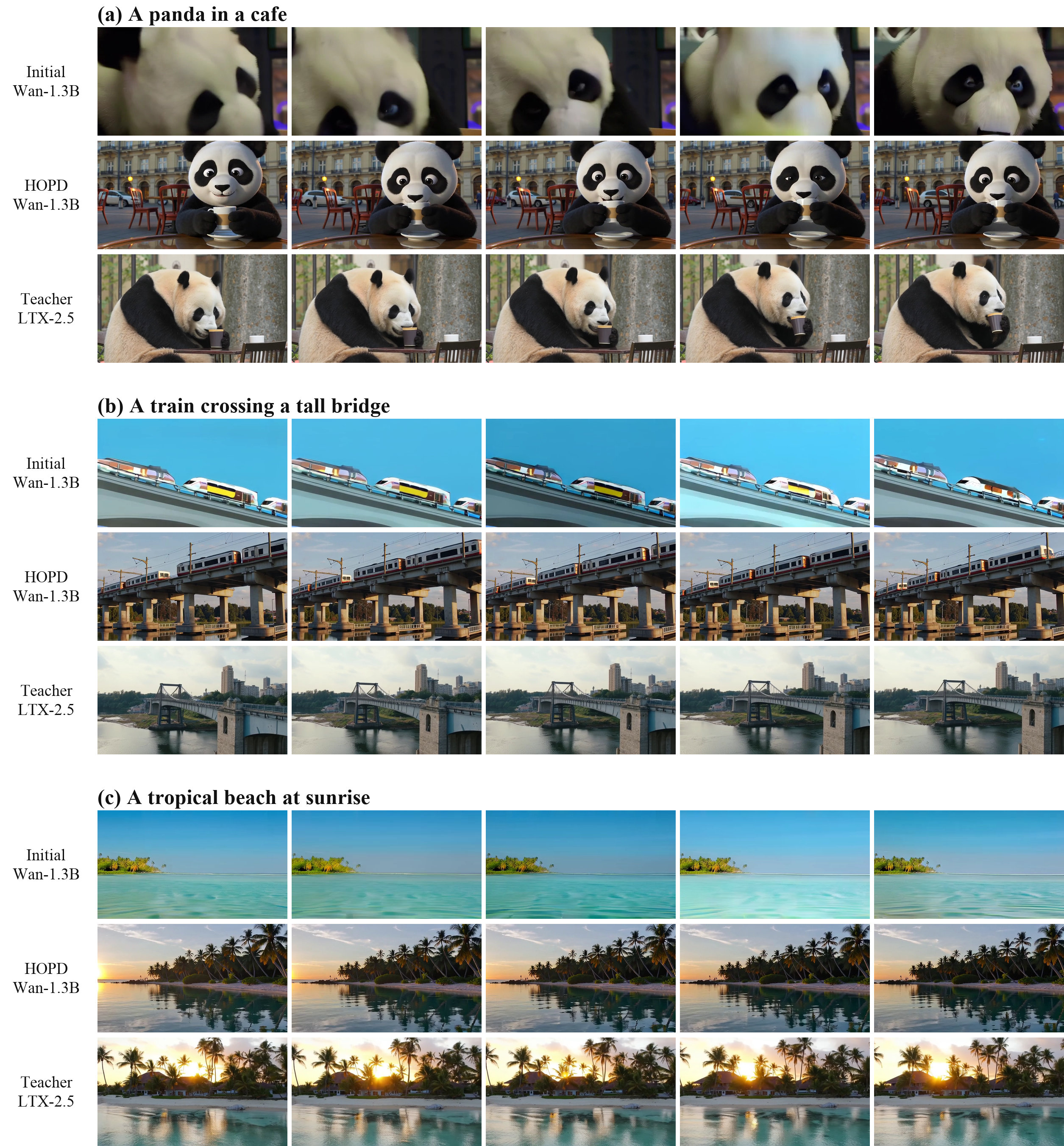}
  \caption{VBench comparisons of the initial student, HOPD student, and LTX-2.5 teacher: (a) a panda in a cafe, (b) a train crossing a tall bridge, and (c) a tropical beach at sunrise.}
  \label{fig:supp_video_benchmark_panda_landmarks}
\end{figure*}

\paragraph{Benchmark comparisons.}
Figures~\ref{fig:supp_video_benchmark_motion}--\ref{fig:supp_video_benchmark_panda_landmarks} compare the initial Wan2.1-T2V-1.3B student, its HOPD student distilled from LTX-2.5, and the LTX-2.5 teacher on six VBench prompts.
The initial and HOPD students generate at $256{\times}448$, while the teacher generates at $384{\times}672$.
The HOPD student uses EMA weights after 800 student updates and CFG 1, the initial student uses CFG 3.5, and the teacher uses CFG 3 with STG 1.
Each example shows five corresponding frame indices in temporal order, with rows ordered as initial student, HOPD student, and teacher.

\newpage
\subsection{Distillation During Pretraining}
\label{sec:supp_qualitative_pretraining}

\begin{figure*}[p]
    \centering
    \includegraphics[width=\textwidth]{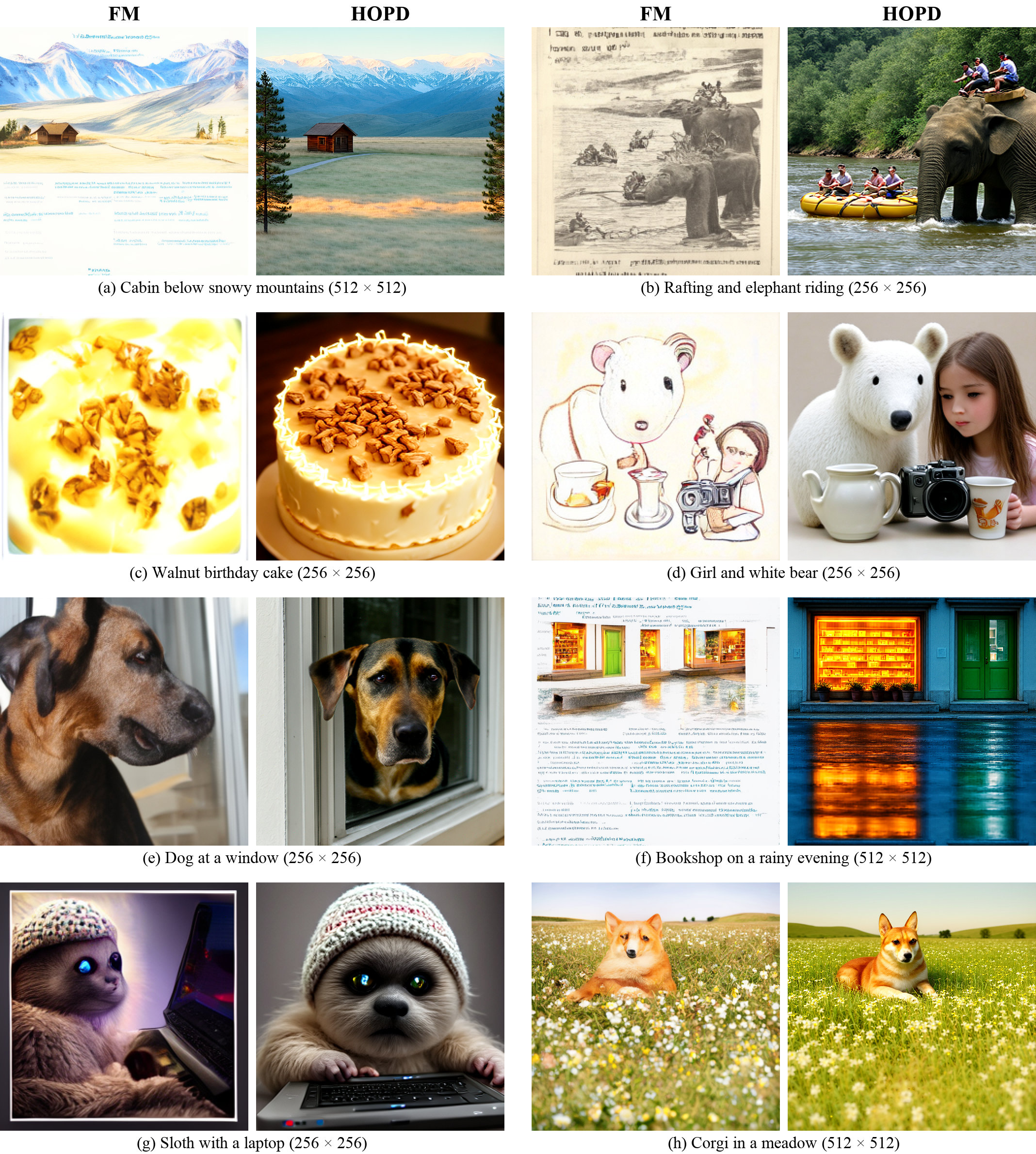}
    \caption{\textbf{1.02B student DiT} outputs before and after HOPD continuation from the FM checkpoint, using \textbf{FLUX.2-klein-base-4B} as the teacher. Each pair is labeled with its native output resolution.}
    \label{fig:supp_pretraining_additional}
\end{figure*}

Figure~\ref{fig:supp_pretraining_additional} shows eight additional FM/HOPD comparisons during pretraining.
Each pair compares the FM checkpoint after 120k updates with the model after 600 additional HOPD student updates from that checkpoint.
All examples use CFG 3 with the same prompt and seed within each pair.
The $256{\times}256$ HPDv2 and DrawBench examples use live weights for both models, 50 Euler steps, and the native FLUX.2 time grid.
The $512{\times}512$ examples use FM EMA weights and HOPD live weights with 60 Euler steps.
The native output resolution is marked for each pair, and all samples are displayed at the same size.

\subsection{Cross-space Image Distillation}
\label{sec:supp_qualitative_image}

\begin{figure*}[p]
    \centering
    \includegraphics[width=\textwidth]{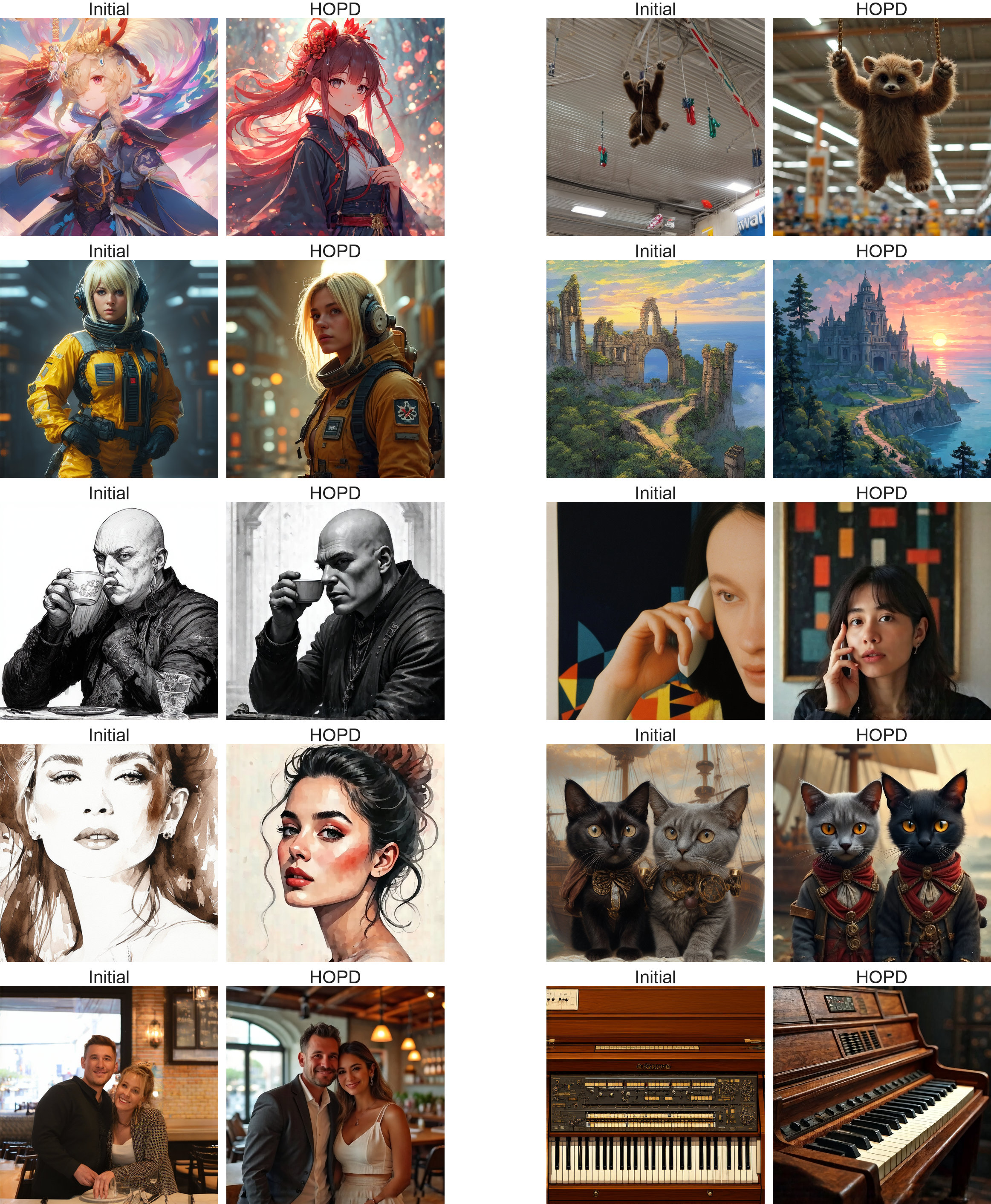}
    \caption{Cross-space distillation of \textbf{SD3.5-Medium} from \textbf{FLUX.1-dev}. Each pair shows initialization (left) and HOPD (right).}
    \label{fig:supp_crossimg_additional}
\end{figure*}

Figure~\ref{fig:supp_crossimg_additional} shows additional comparisons between the initial SD3.5-Medium model and HOPD after distillation from FLUX.1-dev.
These selected examples illustrate changes in visual detail and composition across photographic and artistic prompts, complementing the quantitative results.

\begin{figure*}[p]
    \centering
    \includegraphics[width=\textwidth]{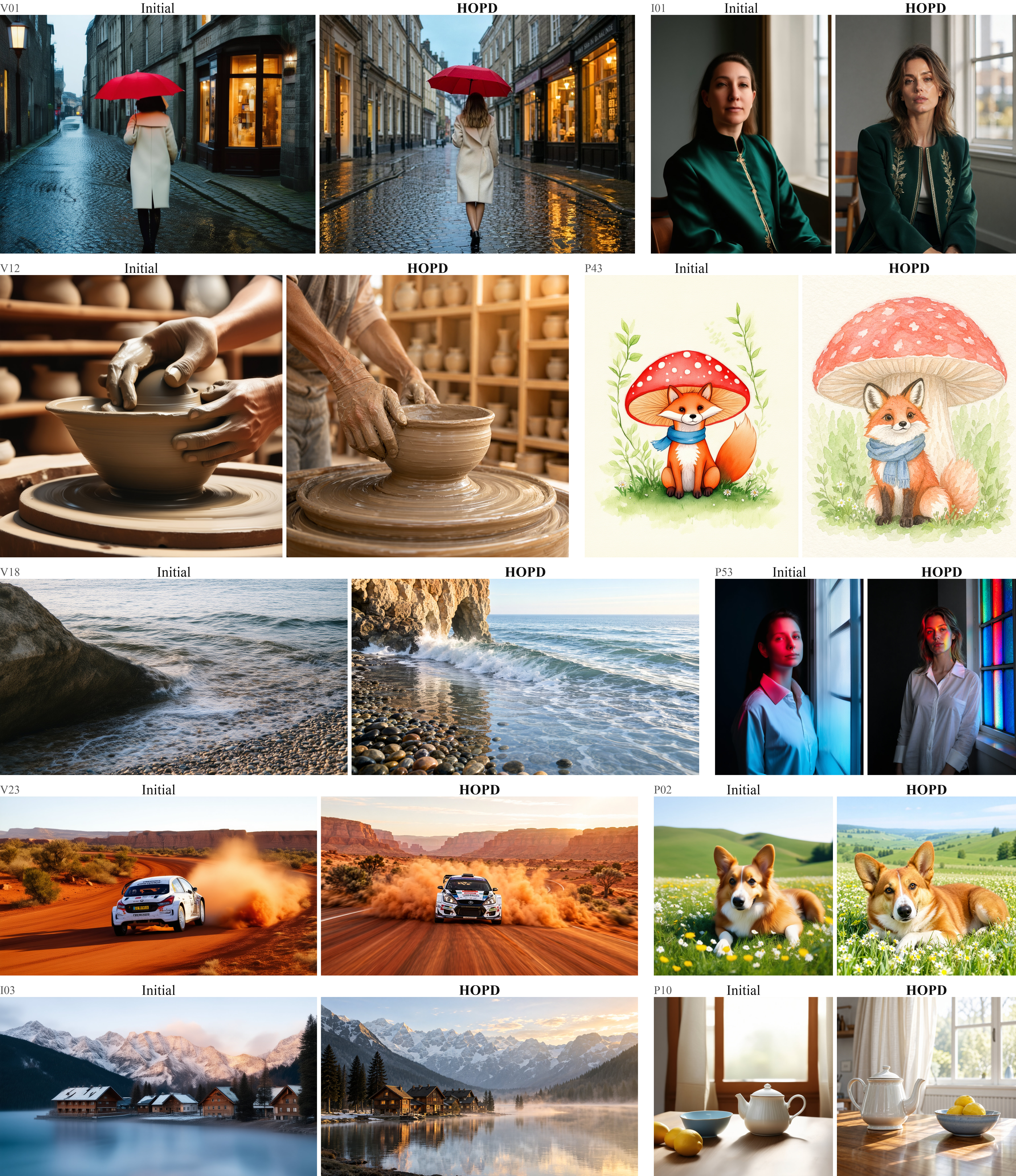}
    \caption{\textbf{SD3.5-Medium} before and after HOPD distillation from \textbf{MOSS-Image-SFT}.}
    \label{fig:supp_moss_sft_additional_1}
\end{figure*}

Figure~\ref{fig:supp_moss_sft_additional_1} shows ten additional comparisons using MOSS-Image-SFT~\cite{ai2026moss} as the teacher.
Each pair shows the initial SD3.5-Medium model (left) and HOPD (right), generated with matched prompts and initial noise.
The examples cover portraits, animals, landscapes, and interiors at approximately one-megapixel resolution with varied aspect ratios.

\end{document}